\PassOptionsToPackage{cleveref}{jmlrutils}
\PassOptionsToPackage{capitalise,noabbrev,nameinlink}{cleveref}
\PassOptionsToClass{12pt,cleveref}{jmlr}
\documentclass{jmlr}
\jmlrproceedings{}{}
\jmlryear{2027}
\usepackage{times}
\usepackage{booktabs,xurl}
\usepackage{microtype}
\crefname{lemma}{Lemma}{Lemmas}
\crefname{proposition}{Proposition}{Propositions}
\crefname{corollary}{Corollary}{Corollaries}
\crefname{algorithm}{Algorithm}{Algorithms}
\LinesNumbered
\usepackage{tcolorbox}
\title[Hidden Geometry and Minimax Regret]{On the Hidden Geometry and Minimax Regret in Stochastic Bandit Convex Optimization}
\setcitestyle{aysep={,},citesep={,}}
\hypersetup{hidelinks,pdfauthor={},pdftitle={On the Hidden Geometry and Minimax Regret in Stochastic Bandit Convex Optimization}}
\author[Nguyen and Do]{%
\Name[D.H. Nguyen]{Nguyen Duc Hai} \Email{duchai001@e.ntu.edu.sg}\\
\addr College of Computing and Data Science, Nanyang Technological University, Singapore%
\AND
\Name[N.T. Do]{Do Ngoc Tuan} \Email{tuan.dongoc@phenikaa-uni.edu.vn}\\
\addr Phenikaa School of Information Technology, Phenikaa University, Hanoi 12116, Vietnam
}
\allowdisplaybreaks[2]
\begin{document}
\maketitle
\begin{abstract}
We study stochastic bandit convex optimization with one observation per round and independent standard Gaussian noise. We investigate losses that reveal a quadratic signal only when a $d$-dimensional output lies near an unknown linear function of an input with the same dimension. Outside this region, the learner observes a noisy distance to its center (a \emph{wall}), measured in an $\ell_p$ norm. For every fixed $p\in[1, \infty]$, we determine the minimax expected regret up to constants over $n$ rounds at the worst signal scale revealed to the learner before play. At long horizons, the rate is $d^{1 + 2/(3\max\{p, 2\})}\sqrt{n}$, as the cost of estimating one center determines how far from the origin the learner can afford to measure the signal. We prove that, even on the same Euclidean action ball with identical signal strength and wall slope, the Euclidean distance gives regret of order $d^{4/3}\sqrt{n}$ while the sup norm gives order $d\sqrt{n}$. Our lower bound covers every wall norm, and its long-horizon term is largest, up to constants, for the Euclidean norm, so it cannot certify an exponent above $4/3$. 
\end{abstract}


\section{Introduction}
Consider a typical learner in stochastic convex optimization, which tries to locate the minimum of a quadratic from noisy function values (the so-called \emph{bandit} feedback). This, in fact, is a setting whose minimax regret in high dimension is still open (see \cref{sec:related}). For a quadratic with identity Hessian, subtracting the values at opposite points helps one locate a component of the minimizer. Now, suppose that the learner must also predict an unknown linear function of the query. In this situation, a poor prediction replaces the quadratic value by a distance to the correct prediction. The quadratic gives a stronger signal as it is farther from the origin, but a larger prediction error can hide that altogether. 

This challenge arises from the lower bound of \citet{rajaraman26} for stochastic bandit convex optimization. Over $n$ rounds, their Euclidean construction forces regret of order at least $d^{4/3}\sqrt{n}$ at long horizons, whereas the linear bandit benchmark is $d\sqrt{n}$. Here, $d$ is the dimension of each of two action blocks, yielding a total dimension of $2d$. So, what accounts for the extra factor $d^{1/3}$? In particular, \emph{does the learner have to pay this price whenever it must find an unknown linear map to observe the quadratic?} 

We answer this question by changing only the norm used to measure the prediction error. Let $x$ and $y$ be the input and predicted output, respectively. The loss is the larger of a quadratic signal with minimizer $u$ and a penalty proportional to $\|y - Wx\|_p$ where both $u$ and the map $W$ are unknown. We call this penalty \emph{the wall}, whose geometry determines what the learner can infer from a missed prediction. A Euclidean distance aggregates the squared error of all coordinates, while a sup norm can tell the learner whether every coordinate in a proposed block is accurate. This difference alone changes the long-horizon rate from $d^{4/3}\sqrt{n}$ to $d\sqrt{n}$ even on a common Euclidean ball (Proposition \ref{prop:ball}).

The answer bears on the open exponent of $d$, which lies between the lower bound $4/3$ and the upper exponents $17/12$, about $1.408$ and $3/2$ (\cref{sec:related}). The extra factor $d^{1/3}$ is the cost of finding $Wx$. For every wall norm, the bound of \cref{prop:section} is at most of order $d^{4/3}\sqrt n$ at long horizons, and matching upper bounds show that the losses themselves stay within this order for every $\ell_p$ wall and, up to a logarithmic factor, every weighted Euclidean wall (\cref{th:diag}). Therefore, an exponent above $4/3$ needs a different hard loss family or a different information argument.

\paragraph{Our results.}
We show that the wall norm determines the exponent. For an $\ell_p$ wall and the worst signal scale, which is revealed to the learner, \cref{th:main} gives the minimax regret at every horizon up to constants depending on $p$, and its long-horizon order is $d^{1+2/(3\max\{p,2\})}\sqrt n$. \cref{cor:common} separates two walls at the same slope and signal scale, with $\Theta(d^{4/3}\sqrt n)$ for the Euclidean norm and $\Theta(d\sqrt n)$ for the sup norm, whose unit ball is a cube. \cref{prop:ball} proves the same two rates when the action set is a Euclidean ball.

The exponent comes from the cost of locating $Wx$. For wall slope $\kappa$ and accuracy $E\le d^{1/p-1/2}/32$, \cref{prop:calib} shows that order $\mathcal K_p/(\kappa E)^2$ queries with $\mathcal K_p=d^{1+2/\max\{p,2\}}$ are necessary and sufficient to estimate $Wx$ at one input, even when the learner knows the only input direction on which $W$ acts. Balancing this cost against the cost of measuring $u$ gives the long-horizon rate $(\mathcal K_p/d)^{1/3}d\sqrt n$. \cref{prop:section} gives a regret lower bound for every norm in terms of the volume and inradius of the sections of its unit ball. For a Euclidean wall with a known output space of dimension $b$, \cref{th:rank} shows that the long-horizon rate is $d\sqrt n$ times $\max\{1,(b^2/d)^{1/3}\}$. If the wall gives weight $\lambda<1$ to all but $b$ output coordinates, these coordinates raise the rate only after a horizon of order $\lambda^{-2}$ (\cref{prop:weighted}).

\paragraph{Techniques.}
The estimators of $Wx$ depend on the wall, and we count their queries at fixed confidence in units of $(\kappa E)^{-2}$. For finite $p\ge2$, differences of powered distances isolate one output coordinate, and order $d^{1+2/p}$ queries estimate $Wx$ at one input. For $1\le p<2$, dense sign patterns measure all coordinates together with order $d^2$ queries. For the sup norm, one pair of queries tests a whole block of coordinates. A tree of such tests, which is related to pooled testing \citep{dorfman43} and noisy computation trees \citep{feige94}, needs queries of order $d$. At intermediate horizons and finite $p\ge2$, a random input basis keeps queries with output zero inside the tube on average, so the learner estimates $Wx$ only at its final estimate of the minimizer. The lower bounds on queries and on regret combine posterior information with the Sobolev inequality \citep{talenti76}, the Brunn--Minkowski inequality for translated sections and Bayesian score bounds \citep{gill95}.

\paragraph{Position relative to the Euclidean tube.}
\citet{rajaraman26} also prove a lower bound of order $\sqrt d\,n^{3/4}$ for $d^2\le n\le d^{10/3}$. On their Euclidean family they match both bounds up to logarithmic factors by localizing directions, taking signed queries and estimating $Wx$ at one input. We build on this strategy and on their posterior-information method. Our contributions are the dependence on the wall norm and the output section, estimators of $Wx$ with matching query lower bounds for every $\ell_p$ wall, and matching rates free of logarithmic factors for each fixed $p$. The effective linear map in their construction depends on the signal scale. We use a hard maximum with a constant offset in the signal, which gives the tube positive thickness for every wall and makes the mean outside it equal to the wall height. The map $W$ and the two scales then vary independently, so different norms are compared at common scales, including on the Euclidean ball used in their construction.

\section{Related Work}\label{sec:related}
In stochastic bandit convex optimization, a learner queries a fixed unknown convex loss function and observes one noisy value per round. However, for such a fixed loss, the dimension dependence of the minimax regret over $n$ rounds remains largely unknown. Historically, spherical smoothing gives regret of order $\sqrt d\,n^{3/4}$ \citep{flaxman05}, while localization and kernel exploration attain $\sqrt n$ growth with polynomial dimension factors \citep{agarwal13,bubeck21,lattimore21}. Newton methods achieve $\widetilde O(d^{3/2}\sqrt n)$ in the unconstrained problem and on the Euclidean ball, up to lower-order terms \citep{lattimore23,fokkema24}, and \citet{bakhtiari26} further prove the same rate for adversarial bounded losses. For Lipschitz losses on the Euclidean ball with independent sub-Gaussian noise, a recent preprint \citep{mt0svg26} reports $\widetilde O(d^{17/12}\sqrt n)$. When every observation lies in $[0,1]$, \citet{peng26} discover the exponent $(345+\sqrt2)/246\approx1.408$ on the ball without a Lipschitz condition. On the lower side, \citet{rajaraman26} raise the order $d\sqrt n$ known from linear and quadratic losses \citep{dani08,shamir13} to $d^{4/3}\sqrt n$ for $n\ge d^{10/3}$.

Minimax regret for linear bandits is characterized on ellipsoids \citep{zhang25}. For simple regret on quadratics, the Hessian spectrum determines the optimal allocation of queries, and a Lipschitz Hessian permits a related local analysis \citep{yu23,yu24}. We differ by considering that the Hessian is known, and the difficulty lies in finding queries that reveal the minimizer. Strong convexity, smoothness and second-order structure support further regret guarantees \citep{hazan14,suggala24}. Thompson sampling is shown to incur large Bayesian regret on some high-dimensional convex problems \citep{bakhtiari25}. Meanwhile, higher-order smoothing yields derivative estimates \citep{bach16,akhavan20,akhavan24} whose bias and variance affect optimization \citep{hu16}. Two-evaluation methods proposed by \citet{duchi15} and \citet{yu26} exploit paired randomness or gradient variation. In this work, the signed probes carry independent noise in separate rounds. A comprehensive survey of this field can be found in \citet{lattimore26}. 

\section{Preliminaries and Minimax Rates}\label{sec:model}
\paragraph{Model.} We consider a horizon of $n$ rounds. In round $t$, the learner selects an action $A_t=(x_t,y_t)$ from the history and private randomness, and observes $Y_t=f(A_t)+\xi_t$. The noises $\xi_t$ are independent standard Gaussians, independent of the private randomness. The input $x$ and the output $y$ both have dimension $d$. With $B_2^d$ being the closed Euclidean unit ball, the action set is $\mathcal A = B^d_2 \times [-3, 3]^d$. The loss $f$ has unknown parameters $W\in\mathbb R^{d\times d}$ and $u\in\mathbb R^d$ and known scales $\kappa,\varepsilon>0$. For $1\le p\le\infty$, put $q=1/p$ with $1/\infty=0$ and define
\begin{align}
 Q_u(x)&=\tfrac12\|x\|_2^2-\langle x,u\rangle,\nonumber\\
 f_{W,u}^{(p)}(x,y)&=
 \max\{\kappa\|y-Wx\|_p,\ \varepsilon(1+Q_u(x))\},\label{eq:model}\\
 \|W\|_\mathrm{op}&\le1,\quad \|u\|_2\le\tfrac12,\quad
 \rho=\varepsilon/\kappa\le\tfrac18,\quad
 \kappa\le\kappa_p=(3d^q+\max\{1,d^{q-1/2}\})^{-1}, \nonumber
\end{align}
where $\|W\|_\mathrm{op}$ is the Euclidean operator norm.

\paragraph{Terminology.} We define the \emph{wall} as $\kappa\|y-Wx\|_p$, which measures the output residual at the queried input $x$, while the \emph{signal} is $\varepsilon(1+Q_u(x))$. The \emph{tube} is the set of actions where the signal attains the maximum, and $\rho$ sets its thickness. A query outside the tube is \emph{masked}: its mean equals the wall height, and small changes of $u$ leave this mean unchanged. The \emph{centre} at input $x$ is $c=Wx$, and \emph{calibration} at $x$ means estimating this centre. We write $C$ and $C_p$ for universal constants and for constants depending on $p$, respectively. Their values can change between displays, with $\asymp$ hiding universal constants. 

\paragraph{Basic properties.}
It can be seen that the wall is at most $\kappa(3d^q+\max\{1,d^{q-1/2}\})$ by norm comparison. The signal lies in $[7\varepsilon/8,2\varepsilon]$ by completing the square. Both branches are convex, meaning that the loss is convex and in $[0,1]$. The wall and signal are, respectively, $\sqrt2\kappa\max\{1,d^{q-1/2}\}$- and $3\varepsilon/2$-Lipschitz in Euclidean distance, both at most one.

\begin{figure}[t]
\centering
\includegraphics[width=0.6\linewidth]{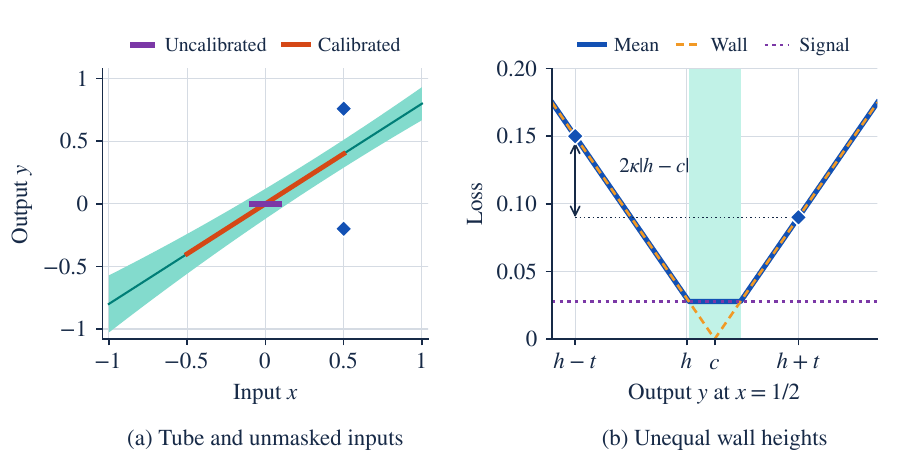}
\caption{The two kinds of query in the loss \eqref{eq:model}, with $d=1$, $W=0.8$, $u=0.4$, $\kappa=0.25$ and $\varepsilon=0.03$. (a) The tube is shaded. Inputs on the purple segment, with output $0$, are unmasked for every $|W|\le1$. Calibrated outputs follow $y=Wx$ and allow the longer orange segment, where the signal varies more. Diamonds mark the two probes shown in (b). (b) The slice at $x=1/2$. Two probes at equal distances from an estimate $h$ of the centre $c$ meet the wall at different heights. The difference is $2\kappa|h-c|$, and the lower probe lies on the side of $c$.}
\label{fig:geometry}
\end{figure}

The action $(u,Wu)$ attains $f^\star=\varepsilon(1-\|u\|_2^2/2)$. Completing the square gives the exact decomposition
\[
 f_{W,u}^{(p)}(x,y)-f^\star
 =\frac{\varepsilon}{2}\|x-u\|_2^2
 +\big[\kappa\|y-Wx\|_p-\varepsilon(1+Q_u(x))\big]_+ ,
\]
where $[r]_+=\max\{r,0\}$. Here, the first term measures input error, while the second vanishes when $\|y-Wx\|_p\le7\rho/8$. At residual at least $2\rho$, the mean is equal to the wall height. The learner does not observe whether a query was masked. \cref{fig:geometry} shows both cases. Playing the origin costs at most $\varepsilon/8$ per round.

We define $R_n=\sum_{t=1}^n(f(A_t)-f^\star)$ and $V_n^{(p)}(d,\varepsilon,\kappa)=\inf_\pi\sup_{W,u}\mathbb E_\pi[R_n]$, where the policy $\pi$ may depend on $n,d,p,\varepsilon,\kappa$. The worst case over revealed signal scales is $\mathcal V_p=\sup_{0<\varepsilon\le\kappa/8} V_n^{(p)}(d,\varepsilon,\kappa)$.

\begin{theorem}[The wall norm and the horizon]\label{th:main}
Let $d\ge4$, $n\ge1$, $0<\kappa\le\kappa_p$ and $a_p=d^{1/p-1/2}$. Define
\begin{align}
 D&=d\sqrt n,\qquad L_p=d^{1+2/(3\max\{p,2\})}\sqrt n,\nonumber\\
 F_p&=\max\{D,\sqrt{\kappa d a_p}\,n^{3/4}\},\qquad
 M_p=\min\{n\kappa,F_p,L_p\}.\label{eq:profile}
\end{align}
For each fixed $1\le p\le\infty$, we have $C^{-1}M_p\le\mathcal V_p\le C_pM_p$. The upper bound $V_n^{(p)}\le C_p\min\{n\varepsilon,F_p,L_p\}$ holds at every admissible signal scale.
\end{theorem}

\begin{figure}[t]
\centering
\includegraphics[width=0.6\linewidth]{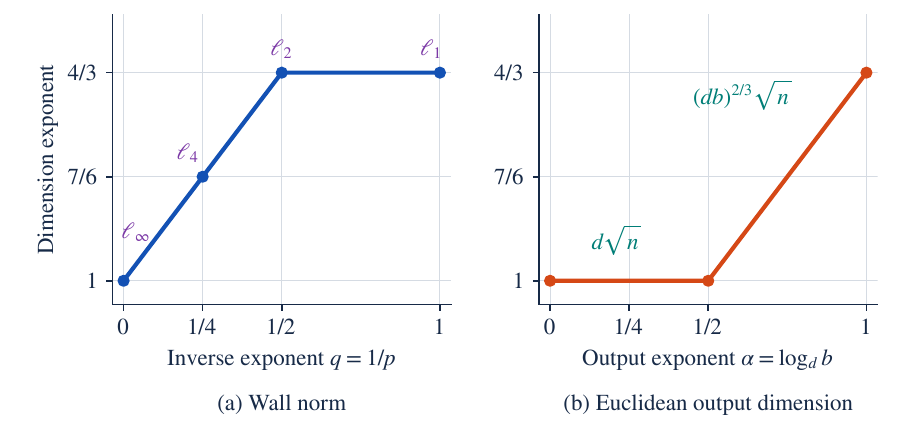}
\caption{Exponent of $d$ in the long-horizon rate at the worst revealed scale. (a) \cref{th:main} gives $1+(2/3)\min\{q,1/2\}$. The exponent is constant for $q\ge1/2$, where dense probes keep the calibration factor in \eqref{eq:cost-to-rate} at $d^2$. (b) \cref{th:rank} gives $\max\{1,2(1+\alpha)/3\}$ for $b=d^\alpha$. The exponent is constant for $b\le\sqrt d$, where calibration costs at most the order of measurement.}
\label{fig:rates}
\end{figure}

The term $D$ is the order of the regret of learning $u$ when $W$ is known. The three terms of $M_p$ correspond to three policies. The learner plays the origin, calibrates only at its final estimate of $u$, or calibrates in all $d$ directions. For $p\le6/5$ we have $a_p\ge d^{1/3}$, and $F_p<n\kappa$ implies $F_p\ge da_p\sqrt n\ge L_p$. Hence $M_p=\min\{n\kappa,L_p\}$ in this range, and the first and third policies suffice. The upper bounds appear in \cref{fp:finitep,thm:dense-power,fp:one-thm} for finite $p$, with constants that depend on $p$ and may diverge as $p\downarrow1$ or $p\to\infty$, and in \cref{th:cube} for the cube. \cref{fig:rates} plots the long-horizon exponent, and \cref{tab:rates} traces it to the cost of calibration.

\begin{corollary}[Separation at common scales]\label{cor:common}
Let $d\ge4$, $2\le p<p'\le\infty$ and $n\ge16d^{3+8/(3p)}$. At the common scales $\kappa=1/(4d^{1/p})$ and $\varepsilon=d^{1+2/(3p)}/(8\sqrt n)$,
\[
 V_n^{(p)}\asymp d^{1+2/(3p)}\sqrt n,\qquad
 V_n^{(p')}\le C_{p'}\,d^{1+2/(3p')}\sqrt n .
\]
The constants in the first relation are universal. For $(p,p')=(2,\infty)$ the two values are $\Theta(d^{4/3}\sqrt n)$ and $\Theta(d\sqrt n)$. The proof can be found in \cref{sec:lower}.
\end{corollary}

\section{What One Wall Measurement Reveals}\label{sec:technique}
A typical policy consists of three phases. First, the learner calibrates at the inputs where it will measure the signal. It then measures $u$ along $d$ orthogonal directions. In the commitment phase, it plays its estimate of $(u,Wu)$ for the remaining rounds. In this section, we derive the calibration cost for each wall and show a way to balance the phases.

\paragraph{Finite $p\ge2$.}
Fix $2\le p<\infty$, $\|x\|_2\le1/2$ and $c=Wx$. Let $h$ be a current estimate of $c$. Suppose $\|h\|_2\le1/2$ and $\|h-c\|_p\le\gamma\le1/2$. Set $e=h-c$, let $\mathbf e_i$ be the $i$th coordinate vector, and put $t=2\gamma+2\rho$. Both probes at $h\pm t\mathbf e_i$ are feasible and lie outside the tube. Writing $\Delta_\pm=\|e\pm t\mathbf e_i\|_p$ and $s=e_i$, subtraction gives
\begin{equation}
 \Delta_+^p-\Delta_-^p=(t+s)^p-(t-s)^p. \label{eq:keypower}
\end{equation}
The contribution $\sum_{j\ne i}|e_j|^p$ of the other coordinates cancels. The right side is increasing in $s$ with derivative at least $2pt^{p-1}$, so it determines $e_i$. The learner averages repeated observations, clips each average to the feasible range of distances, takes powers and inverts. The error of the estimate of $e_i$ is at most $C_p$ times the two errors in the averaged distances.

With $m$ repetitions per sign, the root mean squared $\ell_p$ error of the $d$ coordinate estimates is at most $C_pd^{1/p}/(\kappa\sqrt m)$. At fixed confidence, $C_pd^{1+2/p}/(\kappa E)^2$ queries therefore reduce the error to $E$. The procedure in \cref{lem:powertrack} halves the error in stages, so most queries lie close to the tube. For a target accuracy $E>0$ and a confidence parameter $z\ge1$, its output $h$ and its expected regret satisfy
\begin{equation}
 \mathbb E[R_\mathrm{cal}]
 \le C_p\frac{d^{1+2/p}(E+\rho)\log(2z)}{\kappa E^2},
 \qquad \Pr[\|h-c\|_p>E]\le z^{-2}.\label{eq:maintrack}
\end{equation}
The lemma also bounds the second moment of the error on the failure event, which controls the regret caused by an inaccurate centre.

\paragraph{Dense probes for $1\le p<2$.}
For $1<p<2$, displacing one coordinate at a time is inefficient, and each probe displaces all of them. Take a sign matrix $S$ with $d$ orthogonal columns and $J<2d$ rows $S_l$. The probes $h\pm tS_l$ have distances $\Delta_{l,\pm}=\|e\pm tS_l\|_p$ to $c$, and
\[
  \Delta_{l,+}^p-\Delta_{l,-}^p=\sum_{i=1}^d S_{li}\psi_t(e_i),
  \qquad \psi_t(s)=|s+t|^p-|s-t|^p.
\]
Multiplying by $S^\top/J$ separates the coordinates, and applying $\psi_t^{-1}$ recovers each $e_i$. The inverse amplifies noise where $|e_i|$ is large. \cref{app:dense-power} controls this effect through the bound on $\|e\|_p$, which limits the number of large coordinates. The expected calibration regret is at most $C_pd^2(E+\rho)\log(2z)/(\kappa E^2)$.

At $p=1$ the function $\psi_t$ is constant outside $[-t,t]$. Each distance then gives a signed sum of coordinate errors clipped at $t$, plus an intercept. \cref{fp:one} probes at the three radii $t,2t,3t$ with $dt\ge5\rho$. Probes at different radii have $\ell_1$ distance at least $dt$, and two points of the tube at the same input are at most $4\rho$ apart. Hence at least two radii have every probe outside the tube, and a coordinatewise median of the three estimates is accurate. The calibration cost has the same order $d^2$.

\paragraph{Choosing the measurement width.}
Let $v$ be a unit vector and let $h$ estimate $Wv/2$. To estimate $u_v=\langle u,v\rangle$, the learner plays $\pm(\delta v/2,\delta h)$ with width $0<\delta\le1$. Both signs have the same wall height, and the scalar maximum is monotone and $1$-Lipschitz. The difference of the two means is therefore $-\varepsilon\delta\theta u_v$ for some $0\le\theta\le1$, with $\theta=1$ when neither query is masked. Let $\widehat u_v$ be the difference of the two sample means, each over $m$ observations, divided by $-\varepsilon\delta$. Conditional on the past,
\[
 \mathbb E[(\widehat u_v-u_v)^2]
 =(1-\theta)^2u_v^2+\frac{2}{m\varepsilon^2\delta^2}.
\]
Repetition reduces the variance, while the masking bias can only be removed by a more accurate centre or a smaller width.

For $d$ orthogonal directions, take $m=\lceil\sqrt n/(\varepsilon\delta)\rceil$. The measurement phase costs order $dm\varepsilon$, and the variance adds order $nd/(m\varepsilon\delta^2)$ to the commitment phase. Both are of order $D/\delta$. The centre error is multiplied by $\delta$ in the played action, so calibration to accuracy $E=\rho/(2\delta)$ suffices.

Suppose that calibrating one centre costs regret of order $\mathcal K(E+\rho)\log(2z)/(\kappa E^2)$, where the \emph{calibration factor} $\mathcal K\ge d$ depends on the wall. The $d$ calibrations then cost order $d\mathcal K\delta\log(2z)/\varepsilon$. A small width makes calibration cheap but measurement expensive, and learning improves on the origin only once $n\varepsilon$ exceeds $D/\delta$. Equating the two costs at this scale, with $z$ of constant order, gives
\begin{equation}
 \delta=(d/\mathcal K)^{1/3},\qquad
 D/\delta=(\mathcal K/d)^{1/3}\,d\sqrt n.\label{eq:cost-to-rate}
\end{equation}
The wall norm enters this rate through $\mathcal K$ alone, and \cref{tab:rates} lists its values. For $2\le p<\infty$, \eqref{eq:maintrack} gives $\mathcal K=d^{1+2/p}$, hence $\delta=d^{-2/(3p)}$ and $D/\delta=L_p$. At larger scales $z=n\varepsilon/L_p$, and the calibration cost is of order $L_p\log(2z)/z$. The next result shows that, for accuracies $E\le a_p/32$, no adaptive procedure calibrates with fewer queries, up to constants, even when it may query other inputs. The directional calibrations use $E=\rho/(2\delta)=(za_p/2)(L_p/F_p)^2$, which lies in this range whenever $F_p\ge4\sqrt z\,L_p$. \cref{app:experiment} simulates the dependence on $d$ and $p$.

\begin{proposition}[Query complexity of calibration]\label{prop:calib}
Let $d\ge4$, $1\le p\le\infty$, $\mathcal K_p=d^{1+2/\max\{p,2\}}$, and let $\kappa\le\kappa_p$ and $\varepsilon\le\kappa/8$ be known. Fix a known input $x_\circ$ with $\|x_\circ\|_2=1/2$ and an accuracy $0<E\le a_p/32$. Let $\mathcal N_p(E)$ be the least worst-case expected number of queries with which an adaptive procedure returns $\widehat c$ satisfying $\Pr[\|\widehat c-Wx_\circ\|_p\le E]\ge2/3$ for all admissible $(W,u)$. Then
\[
 \frac{\mathcal K_p}{50(\kappa E)^2}\le\mathcal N_p(E)\le C_p\frac{\mathcal K_p}{(\kappa E)^2}.
\]
The lower bound holds even for a learner that knows $u=0$ and $W=2bx_\circ^\top$ for some unknown $b$ with $\|b\|_2\le1$. \cref{app:calib} gives the proof.
\end{proposition}
The learner of the lower bound knows which input direction matters, so the cost comes entirely from the $d$ unknown output coordinates and the wall norm.

\begin{table}[t]
\centering
\footnotesize
\begin{tabular}{@{}llccc@{}}
\toprule
Wall & Probes & $\mathcal K$ & Width $\delta$ & Rate$/\sqrt n$\\
\midrule
$1\le p<2$ & all coordinates, orthogonal signs & $d^2$ & $d^{-1/3}$ & $d^{4/3}$\\
Euclidean, $p=2$ & one coordinate & $d^2$ & $d^{-1/3}$ & $d^{4/3}$\\
$\ell_4$, $p=4$ & one coordinate & $d^{3/2}$ & $d^{-1/6}$ & $d^{7/6}$\\
Cube, $p=\infty$ & blocks of coordinates & $d$ & $1$ & $d$\\
\bottomrule
\end{tabular}
\caption{From calibration cost to long-horizon rate by \eqref{eq:cost-to-rate}. Calibrating one centre to accuracy $E\le a_p/32$ at fixed confidence takes order $\mathcal K/(\kappa E)^2$ queries (\cref{prop:calib}).}\label{tab:rates}
\end{table}

\cref{alg:finite} states the policy. There, $\mathrm{Calibrate}(x,E,z)$ is the estimator of $Wx$ in \cref{lem:powertrack} and $\Pi_{1/2}$ projects onto the Euclidean ball of radius $1/2$.

\begin{algorithm2e}[t]
\footnotesize
\caption{Signed queries for $2\le p<\infty$ at revealed scales}\label{alg:finite}
\DontPrintSemicolon
\SetAlgoLined
Set $H=\min\{F_p,L_p\}$, $\delta=D/H$ and $z=n\varepsilon/H$\;
\If{$z\le1$}{Play $(0,0)$ throughout and stop\;}
\eIf{$F_p\le L_p$}{
Draw a Haar orthonormal basis $(v_j)_{j=1}^d$ and set all $h_j=0$\;
}{
Set $v_j=\mathbf e_j$ and $h_j=\mathrm{Calibrate}(v_j/2,\rho/(2\delta),z)$ for $j=1,\ldots,d$\;
}
\For{$j=1,\ldots,d$}{
Play $\pm(\delta v_j/2,\delta h_j)$ for $m=\lceil\sqrt n/(\varepsilon\delta)\rceil$ rounds per sign\;
From the two sample means set $\widehat u_j=-(\bar Y_j^+-\bar Y_j^-)/(\varepsilon\delta)$\;
}
Set $\widetilde u=\Pi_{1/2}(\sum_j\widehat u_jv_j)$ and $h=\mathrm{Calibrate}(\widetilde u,\rho/2,z)$\;
Play $(\widetilde u,h)$ for the remaining rounds\;
\end{algorithm2e}

\paragraph{Why a random basis matters.}
When $F_p\le L_p$, the policy measures with $h_j=0$. In a fixed basis, $W$ can mask exactly the directions that carry most of $u$. A uniformly random (Haar) orthonormal basis prevents this. Each column $v$ is uniform on the sphere, and $\mathbb E[\|Wv\|_p^8]\le C_p a_p^8$ for fixed $2\le p<\infty$. With $\delta=D/F_p$ and $z=n\varepsilon/F_p>1$, a direction is masked only if $\|Wv\|_p>\rho/\delta$, and $\rho/\delta\ge za_p$. Since $\mathbb E[\langle u,v\rangle^4]=3\|u\|_2^4/(d(d+2))$, the Cauchy--Schwarz inequality gives
\[
 d\,\mathbb E[\langle u,v\rangle^2\mathbf 1_{\{\|Wv\|_p>\rho/\delta\}}]
 \le C_p\|u\|_2^2 z^{-4}.
\]
The left side is the expected squared part of $u$ lost to masking, and no union bound over directions is needed. The final input still needs calibration, because it is aligned with $u$. For $W=\mathbf e_1\mathbf e_1^\top$ and $u=\mathbf e_1/2$, a uniform unit input has a centre of root mean squared norm $1/\sqrt d$, and the input $u$ has a centre of norm $1/2$. For $1\le p\le2$, $\|Wv\|_p\le a_p$ for every unit $v$, so the coordinate basis suffices.

\paragraph{Block tests for the cube wall.}
Let $h$ estimate $c=Wx$ with coordinate errors at most $\gamma$, and let $t=4\gamma+2\rho$. To test proposed values $\bar h_i$ on a block $\mathcal B$ of coordinates, query $\bar h_i\pm t$ on $\mathcal B$ and $h_i$ elsewhere. Both queries lie outside the tube, and the larger distance equals $t+\max_{i\in\mathcal B}|\bar h_i-c_i|$. Thus, there are two means for testing the whole block. First, calibration can be used to arrange the blocks in a binary tree. In that tree, a leaf estimates one coordinate from the signed difference, while a parent merges the values proposed by its two children, tests the merged block, and restarts both children if the test fails. Larger blocks receive more reliable tests because restarting them costs more. The number of blocks halves at each level, so the expected number of queries is of order $d$ at fixed scales, accuracy and confidence (\cref{app:group}). The cube upper bounds hold for martingale-difference noise with conditional variance at most one.

\section{A Lower Bound for Every Wall Norm}\label{sec:lower}
Let $N$ be any norm on $\mathbb R^d$ with unit ball $B_N=\{z:N(z)\le1\}$, and replace the wall in \eqref{eq:model} by $\kappa N(y-Wx)$. Write $V_n(N,\varepsilon,\kappa)$ for the minimax expected regret, with $\kappa$ small enough that the loss stays in $[0,1]$. The bound can restrict the range of $W$ to a subspace $\mathcal Y$ of outputs and optimize over $\mathcal Y$. Volume in a subspace is taken in orthonormal coordinates.

\begin{proposition}[A lower bound from an arbitrary section]\label{prop:section}
Let $\mathcal Y\subseteq\mathbb R^d$ be a subspace of dimension $4\le k\le d$. Define
\begin{align}
 v_{\mathcal Y} &=\operatorname{vol}_k(B_N\cap \mathcal Y)^{1/k},\qquad
 a_{\mathcal Y}=\frac{2\exp(1)}{\sqrt d\,v_{\mathcal Y}},\qquad
 g_{\mathcal Y}=\max_{z\in \mathcal Y,\ \|z\|_2=1} N(z),\label{eq:section-parameters}\\
 H_{\mathcal Y}&= d k^{1/3}(a_{\mathcal Y}/g_{\mathcal Y})^{2/3},\nonumber\\
 \varepsilon_{\mathcal Y}&=\frac18\min\big\{\kappa,
           \sqrt{\kappa d a_{\mathcal Y}}\,n^{-1/4},H_{\mathcal Y} n^{-1/2}\big\}.\label{eq:section-critical}
\end{align}
For every $0<\varepsilon\le\varepsilon_{\mathcal Y}$,
\begin{equation}
 \frac{n\varepsilon}{2220}
 \le V_n(N,\varepsilon,\kappa)\le\frac{n\varepsilon}{8}.
 \label{eq:linear-section}
\end{equation}
The lower bound holds for a learner that knows $\mathcal Y$ and knows that $\operatorname{range}(W)\subseteq \mathcal Y$, with queries $y$ anywhere in the original action set. In particular
\begin{equation}
 \sup_{0<\varepsilon\le\kappa/8} V_n(N,\varepsilon,\kappa)
 \ge\frac1{17760}\max\big\{
 \min(n\kappa,d\sqrt n), \min(n\kappa,\sqrt{\kappa d a_{\mathcal Y}}\,n^{3/4},H_{\mathcal Y}\sqrt n)\big\}.
 \label{eq:section-envelope}
\end{equation}
Without a restriction on the range of $W$, the bound holds with the maximum over $\mathcal Y$.
\end{proposition}

The parameter $a_{\mathcal Y}$ is large when the unit ball of $N$ has small volume in $\mathcal Y$. A query then has a small probability of entering the tube. The parameter $g_{\mathcal Y}$ is the Lipschitz constant of $N$ on $\mathcal Y$, and it bounds the information about $W$ in one wall observation. A large ratio $a_{\mathcal Y}/g_{\mathcal Y}$ makes the wall hard.

\paragraph{Which walls are hardest.}
The inradius of $B_N\cap \mathcal Y$ is $1/g_{\mathcal Y}$. Hence $v_{\mathcal Y}\ge g_{\mathcal Y}^{-1}\operatorname{vol}_k(B_2^k)^{1/k}$, and Stirling's formula gives $a_{\mathcal Y}/g_{\mathcal Y}\le2\sqrt{k/d}$ and $H_{\mathcal Y}\le2(dk)^{2/3}$. The ratio $a_{\mathcal Y}/g_{\mathcal Y}$ is unchanged when $N$ is rescaled. Hence the long-horizon term in \eqref{eq:section-envelope} is at most of order $d^{4/3}\sqrt n$ for every wall norm, and the full Euclidean section attains this order. Raising the exponent $4/3$ therefore requires an argument beyond this section bound. This comparison concerns lower bounds, and we prove matching upper bounds for $\ell_p$ walls and known Euclidean output spaces.

\paragraph{Proof idea.}
Draw $W$ with range in $\mathcal Y$ and $u$ independently from truncated Gaussian priors with coordinate variance of order $1/d$. Let $\mathcal H_t$ be the history after $t$ rounds. The quantity $\ell_t(x)$, defined in \cref{app:section-information}, bounds the posterior Fisher information about $Wx$ up to the factor $kd$. Applying the Sobolev inequality to the square root of the posterior density of $Wx$ gives, for every $y$,
\[
 \mathbb P[N(Wx-y)\le\tau\mid\mathcal H_t]\le 5\tau^2\ell_t(x)/a_{\mathcal Y}^2 .
\]
This includes $y\notin \mathcal Y$, because the Brunn--Minkowski inequality bounds the volume of a translated section by that of the central one. The display has two consequences. At $\tau=2\rho$ it bounds the probability that a query enters the tube. It also shows that a query costs order $\kappa a_{\mathcal Y}/\sqrt{\ell_t(x)}$ on average, so a learner with little information about $Wx$ incurs large regret. One query adds at most order $\kappa^2g_{\mathcal Y}^2\|x\|_2^2$ to the information about $W$. The proof removes an input direction once its posterior information passes a threshold. Small regret limits the total information, so at least $d/2$ directions remain in expectation. On these directions, integration by parts bounds the squared error of the average input $\bar x$ from below. Under this prior, $\mathbb E[\|\bar x-u\|_2^2]\ge1/C$ whenever the Bayes regret satisfies $R\le n\varepsilon$ and
\[
  \frac{n\varepsilon^4}{\kappa^2 a_{\mathcal Y}^2}
  +\frac{n^3\varepsilon^6g_{\mathcal Y}^4}{a_{\mathcal Y}^4k^2d^4}
  \le \frac{d^2}{C} .
\]
The first term bounds the target information from queries that enter the tube by chance. The second bounds the target information that wall observations make accessible. Both are small for $\varepsilon\le\varepsilon_{\mathcal Y}$, and the quadratic term of the regret gives $R\ge n\varepsilon/C$.

\paragraph{The lower bound in \cref{th:main}.}
For $\mathcal Y=\mathbb R^d$ and an $\ell_p$ wall, $a_{\mathcal Y}\ge a_p$ and $g_{\mathcal Y}=\max\{1,a_p\}$, so $H_{\mathcal Y}\sqrt n\ge L_p$. The two terms in \eqref{eq:section-envelope} are then at least $\min\{n\kappa,D\}$ and $\min\{n\kappa,\sqrt{\kappa da_p}\,n^{3/4},L_p\}$, up to the constant. Since $D\le L_p$, the larger of these two minima equals $M_p$ in \eqref{eq:profile}.

\paragraph{Proof of \cref{cor:common}.}
Since $3d^{1/r}+1\le4d^{1/p}$ for $r\in\{p,p'\}$, the slope is admissible for both walls. The condition on $n$ gives $\varepsilon\le\kappa/8$. For the $\ell_p$ wall and $\mathcal Y=\mathbb R^d$, $g_{\mathcal Y}=1$ and $a_{\mathcal Y}\ge d^{1/p-1/2}$, hence $H_{\mathcal Y}\ge d^{1+2/(3p)}$. The condition on $n$ also gives $d^{1+2/(3p)}/\sqrt n\le\sqrt{\kappa da_{\mathcal Y}}\,n^{-1/4}$. Thus $\varepsilon\le\varepsilon_{\mathcal Y}$ and \eqref{eq:linear-section} gives $n\varepsilon/2220\le V_n^{(p)}\le n\varepsilon/8$. \cref{th:main} bounds $V_n^{(p')}$. For the cube, \cref{th:cube} gives $V_n^{(\infty)}\asymp\min\{n\varepsilon,D\}$, and $n\varepsilon/D=d^{1/3}/8$ at $p=2$ is bounded below. \hfill$\square$

\section{Output Dimension and Scope}\label{sec:scope}
Suppose $p=2$ and the learner knows a $b$-dimensional subspace containing the range of $W$, where $1\le b\le d$. Keep the original action set and slope bound. The same rate holds on an actual $b$-dimensional output cube with slope at most $(3\sqrt b+1)^{-1}$. The case of an unknown subspace is open.

\begin{theorem}[A known Euclidean output subspace]\label{th:rank}
For $d\ge4$, $n\ge1$ and either output model, the minimax regret at the worst revealed $0<\varepsilon\le\kappa/8$ is, up to universal constants,
\[
 \min\!\left\{n\kappa,\ 
 \max\{D,\sqrt\kappa\,(db)^{1/4}n^{3/4}\},\ 
 \max\{d,(db)^{2/3}\}\sqrt n\right\}.
\]
If $b^2\le d$, then at every known scale the minimax regret is $\Theta(\min\{n\varepsilon,D\})$.
\end{theorem}

\begin{proof}
\cref{thm:rectupper} gives the upper bound. For $b\ge4$, the $b$th root of the volume of $B_2^b$ is of order $b^{-1/2}$. Thus $a_{\mathcal Y}\asymp\sqrt{b/d}$, $g_{\mathcal Y}=1$ and $H_{\mathcal Y}\asymp(db)^{2/3}$ in \eqref{eq:section-parameters}. For the smaller cube, pad outputs by zeros. Taking the maximum in \eqref{eq:section-envelope} gives the claimed rate. For $b\le3$ the long-horizon term is at most a universal constant times $D$, so \cref{lem:sign} suffices. The same lemma gives the fixed-scale lower bound when $b^2\le d$.
\end{proof}

The threshold $b=\sqrt d$ comes from calibration. A centre with $b$ output coordinates has calibration factor $b^2$. For $b^2\ge d$, taking $\mathcal K=b^2$ in \eqref{eq:cost-to-rate} gives the rate $(b^2/d)^{1/3}d\sqrt n=(db)^{2/3}\sqrt n$. For $b^2\le d$, the $d$ calibrations at width $\delta=1$ cost at most order $D$ once $n\varepsilon\ge D$, where learning starts to improve on the origin.

\paragraph{A Euclidean action set.}
The separation between walls persists when inputs and outputs share one Euclidean norm constraint, as in the standard formulation on a ball.

\begin{proposition}[Separation on the Euclidean ball]\label{prop:ball}
Let $d\ge4$ and $n\ge16d^{10/3}$. Replace $\mathcal A$ by the unit ball $\{(x,y):\|x\|_2^2+\|y\|_2^2\le1\}$ of $\mathbb R^{2d}$, and take $\kappa=1/4$, which this ball admits for both norms, and $\varepsilon=d^{4/3}/(8\sqrt n)$. The losses \eqref{eq:model} with $\|W\|_\mathrm{op}\le1$ and $\|u\|_2\le1/2$ are convex, $1$-Lipschitz and in $[0,1]$ for $p\in\{2,\infty\}$. Their minimax regret is $\Theta(d^{4/3}\sqrt n)$ for $p=2$ and $\Theta(d\sqrt n)$ for $p=\infty$, with universal constants.
\end{proposition}
For the sup norm, the policy in \cref{app:ball} calibrates with coordinate probes at $x/4$, which leaves enough room in the ball for the output displacement.

\paragraph{Anisotropic walls.}
Let the wall be $\kappa\|\Lambda(y-Wx)\|_2$ with weights $\lambda_i=1$ for $i\le b$ and $\lambda_i=\lambda<1$ otherwise. The rate is then the larger of the rate of \cref{th:rank} for the heavy block and the case $p=2$ of \cref{th:main} at slope $\kappa\lambda$, with $n\kappa$ in place of $n\kappa\lambda$ (\cref{prop:weighted}). The latter reaches $d^{4/3}\sqrt n$ only once $n\ge d^{10/3}/(\kappa\lambda)^2$. For general diagonal weights, \cref{th:diag} gives the rate of the hardest isotropic sub-wall, up to the fourth root of the number of distinct weights.

\paragraph{Scope.}
\cref{th:main} describes the worst signal scale revealed to the learner. \cref{cor:common}, the cube wall and Euclidean output spaces with $b^2\le d$ give rates at a fixed scale. For a cube wall, knowing $\varepsilon$ alone suffices to attain $O(\min\{n\varepsilon,D\})$ uniformly over the slope. When neither scale is supplied, the worst-case rate is $\Theta(\min\{n,D\})$. No policy unaware of $\varepsilon$ attains the fixed-scale rate at every signal scale (\cref{app:scales}).

The same information bound applies to general convex losses in $[0,1]$ of oscillation at most $0<s\le1$ with unit Gaussian noise. \cref{th:general} gives the rate $\min\{ns,\sqrt{sd}\,n^{3/4}\}$ on $\mathcal A$ for $d\ge8$ and $ns^2\le d^{10/3}$. The lower-bound exponents at $s=1$ are due to \citet{rajaraman26}, and the dependence on $s$ is new.

\section{Conclusion}\label{sec:conclusion}
The norm that measures the output residual $y-Wx$ determines the minimax regret of hidden-tube losses, because it sets the number of queries needed to locate $Wx$. Balancing this calibration cost against measurement gives the long-horizon rate $(\mathcal K/d)^{1/3}d\sqrt n$, where $\mathcal K$ ranges from $d$ for the cube to $d^2$ for the Euclidean wall. Three questions remain to be addressed. 
\begin{tcolorbox}
\begin{itemize}
    \item[(i)] Which signal scales permit cheaper policies for finite $p$?
    \item[(ii)] How much does the learner pay to discover an unknown output subspace?
    \item[(iii)] Can a different family of convex losses force a larger long-horizon exponent than $4/3$?
\end{itemize}
\end{tcolorbox}


\clearpage
\bibliography{references}
\clearpage\appendix
\crefalias{section}{appendix}
\crefalias{subsection}{appendix}
\section{Notation for the proofs}\label{app:notation}
\cref{tab:notation} lists the symbols shared by the upper-bound proofs. A subscript $t$ on an action, observation or history indexes rounds, and $t$ alone or with a stage index is a probe offset. All other symbols are local to the section that defines them.

\begin{table}[htbp]
\centering
\begin{tabular}{@{}ll@{}}
\toprule
Symbol & Meaning\\
\midrule
$c=Wx$, $h$, $e=h-c$ & centre at input $x$, its current estimate, and the error\\
$\mathbf e_i$ & $i$th coordinate vector\\
$E$, $z$ & target accuracy and confidence parameter of a calibration\\
$k$, $K$, $\gamma_k$, $\beta_k$ & stage, last stage, error bound and failure probability at stage $k$\\
$t$, $m$ & probe offset and number of repetitions per probe\\
$\delta$, $v_j$ & measurement width and $j$th measured direction\\
$u_j$, $\widehat u_j$, $\widetilde u$ & $\langle u,v_j\rangle$, its estimate, and the projected estimate of $u$\\
$\theta_j\in[0,1]$ & fraction of the signal difference left by masking, $1$ if unmasked\\
$D$, $F$, $L$, $H$ & $d\sqrt n$, the rates $F_p$ and $L_p$ of the section, and $\min\{F,L\}$\\
\bottomrule
\end{tabular}
\caption{Symbols shared by \cref{fp:interpolation,app:rect,app:dense-power,fp:one,app:cube,app:weighted,app:diag}.}\label{tab:notation}
\end{table}

\section{Proof of the lower bound for a general norm}
\label{app:section-information}

This appendix proves \cref{prop:section}. The upper bound in \eqref{eq:linear-section} follows by playing $(0,0)$. The first term of \eqref{eq:section-envelope} follows from \cref{lem:sign} at $\varepsilon=\kappa/8$. The second follows from \eqref{eq:linear-section} at $\varepsilon_{\mathcal Y}$.

The proof uses two properties of the action set. It satisfies $\|x\|_2\le1$ and contains $(u,Wu)$ for every parameter in the prior. The lower bounds therefore hold for every such action set and every $\kappa$, including action sets with additional coordinates that do not enter the mean. The proof adapts the posterior-information projections of \citet{rajaraman26}.

\paragraph{A compactly supported prior.}
Identify $\mathcal Y$ with $\mathbb R^k$ by an isometry $U:\mathbb R^k\to \mathcal Y$ and put $W=UT$. Let $T\in\mathbb R^{k\times d}$ and $u\in\mathbb R^d$ be independent under the prior. Their respective densities are proportional to $\phi(T)\chi(\|T\|_\mathrm{op})^2$ and $\phi(u)\chi(2\|u\|_2)^2$, where $\phi$ has independent $\mathcal N(0,1/(64d))$ coordinates in the indicated space and $\chi(s)=\min(1,(2-2s)_+)$. Both normalizers are at least $1/2$. To see this for $T$, take a $1/4$-net of the Euclidean unit sphere in $\mathbb R^d$ of size at most $9^d$ by the disjoint-ball packing argument. The operator norm is at most $4/3$ times the maximum over the net. For each fixed unit vector $x$, $64d\|Tx\|_2^2$ has the $\chi_k^2$ law under $\phi$. Its upper tail at $9d$ is at most $\exp(-(8-\log9)d/2)$ by the Gaussian moment generating function and $k\le d$. The union bound gives $\mathbb P_\phi[\|T\|_\mathrm{op}>1/2]<1/2$ for $d\ge4$. For $u$, $\mathbb P_\phi[\|u\|_2>1/4]\le16\mathbb E_\phi[\|u\|_2^2]=1/4$.

Let $S_0^T,S_0^u$ denote the scores of the two priors, that is, the gradients of their log densities. The expected squared norm of the score of a density $\varrho$ is $4\int\|\nabla\sqrt\varrho\|^2$, with the Frobenius norm for matrices. Applying the product rule, $(r+s)^2\le2r^2+2s^2$, the lower bounds on the normalizers and the $2$- and $4$-Lipschitz cutoff functions gives
\[
 \mathbb E[\|S_0^T\|_F^2]\le16(16k d^2+4)\le257k d^2,
 \qquad
 \mathbb E[\|S_0^u\|_2^2]\le16(16d^2+16)\le272d^2 .
\]
The first prior is invariant under right multiplication by orthogonal matrices. It follows that $\mathbb E[(S_0^T)^\top S_0^T]\preceq257 k d I_d$. Both square-root densities have zero boundary trace, which permits weak integration by parts in the sequel.

\paragraph{Posterior scores.}
Let $\mathcal H_t$ contain the independent random seed and the first $t$ actions and observations. The next action is then $\mathcal H_t$-measurable. Let $\mathcal G_t=\sigma(\mathcal H_t,T,u)$. For each fixed action the loss is Lipschitz in the parameters. At differentiability points its derivative $\Phi_t=\nabla_T f(x_t,y_t)$ is either zero or $-\kappa w_t x_t^\top$ with $\|w_t\|_2\le g_{\mathcal Y}$. Indeed, a displacement $z$ of $Tx_t$ changes the norm by at most $N(Uz)$. The target derivative is $-\varepsilon I_t x_t$, where $I_t$ is the indicator that the query lies in the tube, and $I_t=1$ implies $N(y_t-UTx_t)\le2\rho$ for $\rho=\varepsilon/\kappa$. Ties can be assigned either branch where their derivatives agree. At $x_t=0$ both derivatives are zero. Conditional on a history the parameters have a density, so the differentiability statements apply to the next query almost surely.

The Gaussian likelihood yields joint posterior scores
\[
 \Sigma_t^T=S_0^T+\sum_{s\le t}\xi_s \Phi_s,
 \qquad
 \Sigma_t^u=S_0^u-\varepsilon\sum_{s\le t}\xi_s I_s x_s,
\]
where $\xi_s=Y_s-f(x_s,y_s)$. For each fixed transcript its likelihood is the product of the Gaussian densities at the actions prescribed by that transcript. This justifies differentiating the means with the actions held fixed, including for discontinuous policies. Compact support and bounded weak derivatives of the mean justify differentiation under the marginalization integral. Thus $S_t=\mathbb E[\Sigma_t^T\mid T,\mathcal H_t]$ is the marginal posterior score of $T$. Set $K_t=(kd)^{-1}\mathbb E[S_t^\top S_t\mid\mathcal H_t]$.

\paragraph{A small-ball bound for translated sections.}
Abbreviate $a=a_{\mathcal Y}$ and $g=g_{\mathcal Y}$. Fix a history, an input $x\ne0$, and $\omega\in\mathbb R^d$ with $\omega^\top x=1$. The image $Z=Tx$ has a density $\varrho$ on $\mathbb R^k$. A shift $T\mapsto T+w\omega^\top$ sends $Z$ to $Z+w$. Testing against smooth compactly supported functions and integrating by parts gives the weak score $\mathbb E[S_t\omega\mid Z,\mathcal H_t]$ of $\varrho$. Its Fisher information is at most $kd\,\omega^\top K_t\omega$ by conditional Jensen. Thus $\sqrt\varrho$ has a weak gradient in $L^2$ whose squared norm is one quarter of this information. To see this, apply the weak chain rule to $\sqrt{\varrho+\lambda}-\sqrt\lambda$ and let $\lambda\downarrow0$, with $|\nabla\varrho|/(2\sqrt\varrho)$ as the dominating function.

Let $\Omega$ be a measurable subset of $\mathbb R^k$. By H\"older's inequality its mass is at most $|\Omega|^{2/k}\|\sqrt\varrho\|_{2k/(k-2)}^2$. The sharp Sobolev inequality of \citet{talenti76} bounds the squared norm by $\mathcal S_k\int\|\nabla\sqrt\varrho\|_2^2$, where
\[
 \mathcal S_k=\frac1{\pi k(k-2)}
       \left(\frac{\Gamma(k)}{\Gamma(k/2)}\right)^{2/k}
       \le\frac2{\pi k}.
\]
For the inequality, integrate $(\log\Gamma)'(t)\le\log t$, which follows by Jensen's inequality for the logarithm of a unit-rate gamma variable of shape $t$. Then use $k\ge4$.

Apply this to $\Omega=\{z:N(Uz-y)\le\tau\}$, whose $k$-volume is at most $\tau^k v_{\mathcal Y}^k$ for every $y$. Indeed, $(\Omega-\Omega)/2\subseteq\{z:N(Uz)\le\tau\}$ by symmetry and convexity, and Brunn--Minkowski gives $|(\Omega-\Omega)/2|\ge|\Omega|$. Consequently, writing $\ell_t(x)=\inf_{\omega^\top x=1} \omega^\top K_t \omega$ and using $2\exp(2)/\pi<5$, we have
\begin{align}
 \mathbb P[N(UTx-y)\le\tau\mid\mathcal H_t]
       &\le 5\tau^2\ell_t(x)/a^2,\label{eq:wall-small-ball}\\
 \mathbb E[N(UTx-y)\mid\mathcal H_t]
       &\ge a/(2\sqrt{10\ell_t(x)}).\label{eq:wall-mean}
\end{align}
The second display uses the first at $\tau=a/\sqrt{10\ell_t(x)}$. The first also implies $\ell_t(x)>0$ for $x\ne0$, since some sufficiently large ball has mass one.

\paragraph{Removing learned input directions.}
We keep the input directions along which the posterior information about $T$ is at most a threshold $\Lambda\ge257$. Put $P_0=I_d$. Inductively let $P_t$ project onto the spectral subspace of $P_{t-1}K_tP_{t-1}$ on $\operatorname{range}(P_{t-1})$ with eigenvalues at most $\Lambda$. Thus $\bar P_t=P_{t-1}-P_t$ is the projection removed at time $t$, and $P_tK_tP_t\preceq\Lambda P_t$. The last inequality at $t=0$ follows from the prior bound. When $P_t x\ne0$, testing with $\omega=P_t x/\|P_t x\|_2^2$ gives $\ell_t(x)\le\Lambda/\|P_t x\|_2^2$.

Consider the matrix martingale $\Xi_t=S_0^T+\sum_{s\le t}\xi_s \Phi_sP_{s-1}$. Its increments have conditional mean zero given $\mathcal G_{s-1}$, because each $\Phi_s$ is measurable there. The matrices $B_t=(kd)^{-1}\mathbb E[\Xi_t^\top \Xi_t\mid\mathcal H_t]$ form a positive semidefinite submartingale by conditional Jensen and the tower property. Nested projections give $\Xi_tP_{t-1}=\Sigma_t^TP_{t-1}$, so $P_{t-1}K_tP_{t-1}\preceq P_{t-1}B_tP_{t-1}$ by conditional Jensen. By the spectral definition, $\Lambda\operatorname{tr}(\bar P_t)\le\operatorname{tr}(\bar P_t B_t)$. The latter has expectation at most $\mathbb E[\operatorname{tr}(\bar P_t B_n)]$, since $\bar P_t$ is $\mathcal H_t$-measurable. Summing the orthogonal projections, applying $\sum_t\bar P_t\preceq I_d$ and expanding the martingale second moment yields
\begin{equation}
 \Lambda\mathbb E[\operatorname{tr}(I_d-P_n)]\le257d+
    \frac{\kappa^2 g^2}{kd}
       \sum_{t=1}^n\mathbb E[\|P_{t-1}x_t\|_2^2].
 \label{eq:wall-remove}
\end{equation}
The Bayes regret $R$ satisfies $R+n\varepsilon\ge\sum_t\kappa\mathbb E[N(UTx_t-y_t)]$ because the optimum is at most $\varepsilon$. Apply \eqref{eq:wall-mean} before each observation. Since $\|P_{t-1}x_t\|_2\le1$, the result is
\begin{equation}
 R+n\varepsilon\ge\frac{\kappa a}{7\sqrt\Lambda}
       \sum_{t=1}^n\mathbb E[\|P_{t-1}x_t\|_2^2].
 \label{eq:wall-pay}
\end{equation}
Choose $\Lambda=1028+[28\kappa g^2(R+n\varepsilon)/(akd^2)]^2$. Substitution in \eqref{eq:wall-remove} and \eqref{eq:wall-pay} gives $\mathbb E[\operatorname{tr}P_n]\ge d/2$. The threshold is deterministic and enters only the analysis.

\paragraph{Information about the target.}
The event $I_t=1$ requires entry into the tube of radius $2\rho$. Applying \eqref{eq:wall-small-ball} conditionally at time $t-1$ gives $\mathbb E[I_t\|P_{t-1}x_t\|_2^2]\le20\rho^2\Lambda/a^2$. The vector martingale $\zeta_t=S_0^u-\varepsilon\sum_{s\le t}\xi_s I_s P_{s-1}x_s$ satisfies $P_n\Sigma_n^u=P_n\zeta_n$. Thus
\[
 \mathbb E[\|P_n\Sigma_n^u\|_2^2]
 \le272d^2+20n\varepsilon^2\rho^2\Lambda/a^2.
\]
Write $\bar x=n^{-1}\sum_t x_t$. Integration by parts with respect to $u$ conditional on the transcript gives $\mathbb E[\langle P_n(\bar x-u),\Sigma_n^u\rangle\mid\mathcal H_n]=\operatorname{tr}P_n$. Here $P_n$ and $\bar x$ are fixed under posterior integration. Cauchy--Schwarz, as in the Bayesian information inequality of \citet{gill95}, gives
\begin{equation}
 \mathbb E[\|\bar x-u\|_2^2]
 \ge\frac{d^2/4}{272d^2+20n\varepsilon^2\rho^2\Lambda/a^2}.
 \label{eq:wall-target}
\end{equation}
If $R\ge n\varepsilon$ the claim follows. Otherwise the chosen threshold, $\rho=\varepsilon/\kappa$ and \eqref{eq:section-critical} give
\[
 \frac{n\varepsilon^2\rho^2\Lambda}{a^2}
 \le\frac{1028n\varepsilon^4}{\kappa^2a^2}
       +\frac{3136n^3\varepsilon^6g^4}{a^4 k^2d^4}
 \le d^2\left(\frac{1028}{8^4}+\frac{3136}{8^6}\right)
 \le0.27d^2 .
\]
Then \eqref{eq:wall-target} gives $\mathbb E[\|\bar x-u\|_2^2]\ge1/1110$. The pointwise quadratic regret bound and Jensen's inequality imply $R\ge(n\varepsilon/2)\mathbb E[\|\bar x-u\|_2^2]$, proving \eqref{eq:linear-section}.

\paragraph{Parameters of the $\ell_p$ norms.}
For $N=\|\cdot\|_p$ and $\mathcal Y=\mathbb R^d$, $g_{\mathcal Y}=\max(1,d^{q-1/2})$ and $a_{\mathcal Y}\ge d^{q-1/2}$. For finite $p$, integrate $\exp(-\sum_i |z_i|^p)$ first by coordinates and then by dilation of the unit ball to obtain $v_{\mathcal Y}=2\Gamma(1+q)/\Gamma(1+dq)^{1/d}$. Log convexity gives $\Gamma(1+q)\le1$, and $\Gamma(1+t)\ge t^t\exp(-t)$ follows by integrating $z^t\exp(-z)$ over $z\ge t$. Since $q^{-q}\exp(q)\le\exp(1)$ for $0<q\le1$, $v_{\mathcal Y}\le2\exp(1)d^{-q}$. For the cube $v_{\mathcal Y}=2$.

\section{Upper bound for finite exponents of at least two}
\label{fp:interpolation}
Write $a=d^{1/p-1/2}$, $D=d\sqrt n$, $F=\max\{D,\sqrt{\kappa da}\,n^{3/4}\}$ and $L=d^{1+2/(3p)}\sqrt n$.
\begin{theorem}[Finite wall exponents]\label{fp:finitep}
For $d\ge4$, $n\ge1$ and every fixed $2\le p<\infty$,
\[
 V_n^{(p)}(d,\varepsilon,\kappa)
 \le C_p\min\{n\varepsilon,F,L\}
 \qquad (0<\varepsilon\le\kappa/8,\quad 0<\kappa\le\kappa_p).
\]
Consequently the minimax regret at the worst signal scale, which is revealed to the learner, is of order $\min\{n\kappa,F,L\}$, with constants depending only on $p$.
\end{theorem}

\begin{lemma}[Calibration for an $\ell_p$ wall]\label{lem:powertrack}
Fix $\|x\|_2\le1/2$ and write $c=Wx$. For $E>0$ and $z\ge1$, a procedure with output $h$ satisfies
\begin{align}
 \Pr[\|h-c\|_p>E]&\le z^{-2},\nonumber\\
 \mathbb E[\|h-c\|_p^2\mathbf 1_{\{\|h-c\|_p>E\}}]&\le6E^2z^{-2},\label{fp:track}\\
 \mathbb E[\text{regret of the procedure}]&
 \le C_p\frac{d^{1+2/p}(E+\rho)\log(2z)}{\kappa E^2}.\nonumber
\end{align}
All bounds hold conditionally on the information used to select $x$.
\end{lemma}
\begin{proof}
If $E\ge1/2$, return zero. Otherwise start at $h_0=0$, set $\gamma_k=2^{-k-1}$ and stop after the first stage $K$ with $\gamma_K\le 2E$. At stage $k=0,\ldots,K$, abbreviate $h=h_k$, $\gamma=\gamma_k$, $e=h-c$, and set $t=2\gamma+2\rho$. For each coordinate average $m$ independent observations at each of $(x,h\pm t\mathbf e_i)$. These points are feasible whenever $\|h\|_2\le1/2$. On $\{\|e\|_p\le\gamma\}$ the means are $\kappa \Delta_{i,\pm}$ for $\Delta_{i,\pm}=\|e\pm t\mathbf e_i\|_p$, since $\Delta_{i,\pm}\ge t-\gamma\ge2\rho$. By \eqref{eq:keypower}, $\Delta_{i,+}^p-\Delta_{i,-}^p=\psi_t(e_i)$ with $\psi_t(s)=(t+s)^p-(t-s)^p$ for $|s|\le\gamma$. Here $\psi_t'(s)=p((t+s)^{p-1}+(t-s)^{p-1})\ge 2p t^{p-1}$ by convexity. Clip each empirical mean divided by $\kappa$ to $[0,t+\gamma]$, subtract their $p$th powers, clip that difference to $\psi_t([-\gamma,\gamma])$, and invert $\psi_t$ to obtain $\widehat e_i$. If $\eta_{i,\pm}$ are the noise averages divided by $\kappa$, then
\[
 |\widehat e_i-e_i|\le \tfrac12(3/2)^{p-1}
 (|\eta_{i,+}|+|\eta_{i,-}|).
\]
Choose $h_{k+1}$ as a closest point in $\ell_p$ to $h-\widehat e$ in the intersection of $\{v:\|v\|_2\le1/2\}$ and $\{v:\|v-h\|_p\le\gamma\}$. The intersection always contains $h$. On a successful history it also contains $c$, giving $\|h_{k+1}-c\|_p\le2\|\widehat e-e\|_p$.

Set $\beta_k=\tfrac12z^{-2}(E/\gamma_k)^4$ and take $m=\lceil C_p d^{2/p}(1+\log(1/\beta_k))/(\kappa\gamma_k)^2\rceil$. To see that the next stage succeeds with conditional probability at least $1-\beta_k$, take $r=p+\log(2/\beta_k)$. For a standard Gaussian vector $G$, the triangle inequality in $L^{r/p}$ gives $(\mathbb E[\|G\|_p^r])^{1/r}\le d^{1/p}(\mathbb E[|G_1|^r])^{1/r}\le C d^{1/p}\sqrt r$. Markov's inequality at $\exp(1)$ times this moment bound, applied to each sign, gives $\|\widehat e-e\|_p\le\gamma/4$ with the stated probability by enlarging $C_p$.

Return $h_{K+1}$. The step bound $\|h_{k+1}-h_k\|_p\le\gamma_k$ gives final error at most $\gamma_k+\sum_{j\ge k}\gamma_j=3\gamma_k$ if the first failure occurs at stage $k$. With no failure the error is at most $E$. Since $E<\gamma_K\le2E$, summing $\beta_k$ and $9\gamma_k^2 \beta_k$ gives the first two bounds. Likewise $\mathbb E[\|h_k-c\|_p]\le\gamma_k+\sum_{i<k}3\gamma_i \beta_i\le C\gamma_k$. A query at stage $k$ therefore has expected regret at most $C\kappa(\gamma_k+\rho)$. Summing over $2dm$ queries per stage proves the regret bound by geometric summation in $1/\gamma_k$ and $1/\gamma_k^2$, using $1+\log(1/\beta_k)\le C(\log(2z)+K-k+1)$.
\end{proof}

\paragraph{A random input basis.}
Let $v$ be uniform on the Euclidean unit sphere. For $r\ge p$,
\begin{equation}
 (\mathbb E[\|Wv\|_p^r])^{1/r}\le C a\sqrt r .\label{fp:haar}
\end{equation}
Indeed, for $G$ standard Gaussian, $v=G/\|G\|_2$ is independent of $\|G\|_2$. Thus for any row $w$ of $W$, $(\mathbb E[|\langle w,v\rangle|^r])^{1/r}\le C\|w\|_2\sqrt{r/d}$, since $(\mathbb E[\|G\|_2^r])^{1/r}\ge\sqrt d$. All rows have Euclidean norm at most one. Applying the triangle inequality in $L^{r/p}$ to the sum of coordinate powers proves \eqref{fp:haar}. Taking $r=\max\{p,8\}$ and using monotonicity of moments gives $\mathbb E[\|Wv\|_p^8]\le C_p a^8$. It follows that for every $\lambda\ge za$,
\[
 \Pr[\|Wv\|_p>\lambda]\le C_p z^{-8},\qquad
 \mathbb E[\|Wv\|_p\mathbf 1_{\{\|Wv\|_p>\lambda\}}]\le C_p \lambda z^{-8}.
\]
Each column of a Haar orthonormal basis has this marginal law.

\paragraph{Proof of \cref{fp:finitep}.}
Run \cref{alg:finite} with $F=F_p$ and $L=L_p$, stopping at round $n$, including within a call. Per-round regret is nonnegative, so the regret of the stopped policy is at most that of a policy that completes every phase and plays $n$ commitment rounds. The case $F\le L$ is called the random-basis case, and the case $L<F$ the calibrated case.

For $z\le1$ the origin suffices. Otherwise let $u_j=\langle u,v_j\rangle$. Conditional on the centres and basis, $\widehat u_j$ has mean $\theta_j u_j$, $0\le\theta_j\le1$, and variance $2/(m\varepsilon^2\delta^2)$. Both signs apply the same monotone $1$-Lipschitz map $s\mapsto\max\{s,\text{wall}\}$ to their signal means. In the calibrated case $\theta_j=1$ whenever calibration succeeds. In the random-basis case $\theta_j=1$ whenever $\|Wv_j\|_p\le\lambda:=\rho/\delta$, since then the residual is at most $\rho/2$. Moreover $\lambda=zF^2/(\kappa d n^{3/2})\ge za$. Rotational symmetry gives $\mathbb E[u_j^4]=3\|u\|_2^4/(d(d+2))$. The variables $\|Wv_j\|_p$ and $u_j$ can be dependent, and the Cauchy--Schwarz inequality gives
\[
 \sum_{j=1}^d\mathbb E[u_j^2\mathbf 1_{\{\|Wv_j\|_p>\lambda\}}]\le
 C_p\|u\|_2^2 z^{-4}.
\]
In either case the expected squared estimation error is at most $2d/(m\varepsilon^2\delta^2)+C_pz^{-2}$, also after projection. A measurement costs at most $C_p\varepsilon$ in expectation. In the random-basis case the expected excess wall cost on $\{\|Wv_j\|_p>\lambda\}$ is at most $C_p\kappa\delta\lambda z^{-8}$. In the calibrated case Cauchy--Schwarz and \eqref{fp:track} bound this excess by $C\kappa\delta E z^{-2}$ with $E=\rho/(2\delta)$. The committed action has expected regret at most $(\varepsilon/2)\mathbb E[\|\widetilde u-u\|_2^2]+C\varepsilon z^{-2}$ by the same argument. The measurement and commitment costs thus sum to at most
\[
 C_p\big(D/\delta+d\varepsilon+n\varepsilon z^{-2}\big).
\]
Here $D/\delta=H$ and $n\varepsilon z^{-2}=H/z$. The final calibration costs at most $C_p d^{1+2/p}\log(2z)/\varepsilon\le C_p H$, because $H\ge D$, $d^{1+2/p}\le d^2$ and $\log(2z)/z$ is bounded. In the calibrated case the $d$ directional calibrations cost at most
\[
 C_p\frac{d^{2+2/p}\delta\log(2z)}{\varepsilon}
 = C_p H\frac{\log(2z)}z,
\]
where $d^{2+2/p}\delta=H^2/n$. This proves the upper bound. The matching lower bound is \eqref{eq:section-envelope}. \hfill$\square$

\section{Euclidean walls with a known output space}\label{app:rect}
Let the input have dimension $d$ and the output dimension $b$, with $1\le b\le d$. Thus $W$ maps $\mathbb R^d$ to $\mathbb R^b$, $\|W\|_\mathrm{op}\le1$, $y\in[-3,3]^b$, and $0<\varepsilon\le\kappa/8$ with $\kappa\le(3\sqrt b+1)^{-1}$. The upper bound also holds for a known $b$-dimensional output subspace of $\mathbb R^d$ under the slope bound $\kappa_2$ of \eqref{eq:model}. In that model $\mathbf e_1,\ldots,\mathbf e_b$ denote an orthonormal basis of the subspace. All output queries have Euclidean norm below $3$ and are feasible.

\begin{theorem}[Upper bound for a known output space]\label{thm:rectupper}
Put $D=d\sqrt n$ and define
\[
 F=\max\{D,\sqrt\kappa\,(db)^{1/4}n^{3/4}\},\qquad
 L=\max\{D,(db)^{2/3}\sqrt n\}.
\]
At known scales a policy has expected regret at most $C\min\{n\varepsilon,F,L\}$. A policy with width $\delta=1$ has expected regret at most $CD$ whenever $\varepsilon\sqrt n\ge\max\{d,b^2\}$. Consequently, when $b^2\le d$ the fixed-scale minimax value is $\Theta(\min\{n\varepsilon,D\})$.
\end{theorem}

\paragraph{Calibration.}
Fix $\|x\|_2\le1/2$ before a call, and write $c=Wx$. Given $E>0$ and $z\ge1$, return $0$ if $E\ge1/2$. Otherwise initialize $h_0=0$, let $\gamma_k=2^{-k-1}$, and end after stage $K=\min\{k:\gamma_k\le2E\}$. At stage $k$ use
\[
 \beta_k=\tfrac14 z^{-2}(E/\gamma_k)^4,\quad
 t_k=2\gamma_k+2\rho,\quad
 m_k=\left\lceil\frac{48(b+1+2\log(2/\beta_k))}{\kappa^2\gamma_k^2}\right\rceil .
\]
Collect $m_k$ independent observations at each $(x,h_k\pm t_k\mathbf e_i)$, $i\le b$. For the two means $Y_{i,+}$ and $Y_{i,-}$ compute
\[
 \widehat e_i=\frac{Y_{i,+}^2-Y_{i,-}^2}{4t_k\kappa^2},\qquad
 h_{k+1}=\Pi_{1/2}\big(h_k-\Pi_{\gamma_k}(\widehat e)\big),
\]
where $\Pi_r$ is Euclidean projection onto the centred ball of radius $r$. The returned centre is $h_{K+1}$. Every probe has Euclidean norm at most $1/2+1+1/4<3$ in the output block.

\begin{lemma}[Calibration for a Euclidean wall]\label{lem:rectcenter}
Conditionally on the history fixing $x$, write $w=\|h_{K+1}-c\|_2$, using $w=\|c\|_2$ for immediate return. Then
\[
 \Pr[w>E]\le z^{-2},\qquad
 \mathbb E[w^2\mathbf 1_{\{w>E\}}]\le 6E^2z^{-2}.
\]
The expected total regret of the call is at most $Cb(b+\log(2z))(E+\rho)/(\kappa E^2)$.
\end{lemma}
\begin{proof}
Suppose $e=h_k-c$ satisfies $\|e\|_2\le\gamma_k$. Write $t=t_k$. Both probe distances $\Delta_{i,\pm}=\|e\pm t\mathbf e_i\|_2$ are at least $t-\gamma_k\ge2\rho$ and at most $3t/2$. Thus every mean comes from the wall. Since $\Delta_{i,+}^2-\Delta_{i,-}^2=4te_i$, the noiseless estimate $\widehat e$ equals $e$. Let $\eta_+$ and $\eta_-$ be the vectors of mean noises divided by $\kappa$. For $G\sim\mathcal N(0,I_b)$ and $\lambda>0$, Chernoff's bound for $\|G\|_2^2$ gives $\Pr[\|G\|_2>\sqrt b+\sqrt{2\lambda}]\le\exp(-\lambda)$. Taking $\lambda=\log(2/\beta_k)$ and using the choice of $m_k$ gives $\|\eta_\pm\|_2\le\gamma_k/4$ simultaneously with conditional probability at least $1-\beta_k$. On this event, expansion gives
\[
 \|\widehat e-e\|_2
 \le \tfrac34(\|\eta_+\|_2+\|\eta_-\|_2)
       +\frac{\|\eta_+\|_2^2+\|\eta_-\|_2^2}{4t}
 <\gamma_k/2.
\]
The projections preserve this bound because their balls contain $e$ and $c$, respectively. They also ensure $\|h_{k+1}-h_k\|_2\le\gamma_k$ on every realization.

If the first failed contraction occurs at stage $j$, every subsequent error is at most $\gamma_j+\sum_{i\ge j}\gamma_i=3\gamma_j$. Without a failure the terminal error is at most $\gamma_K/2\le E$. Because $E<\gamma_K\le2E$, summing $\beta_j$ gives at most $z^{-2}$, and summing $9\gamma_j^2\beta_j$ gives at most $3E^2z^{-2}$. For stage $k$ the same argument gives $\mathbb E[\|h_k-c\|_2]\le\gamma_k+3\sum_{j<k}\gamma_j\beta_j\le C\gamma_k$. Each probe's regret is bounded by $\kappa(t_k+\|h_k-c\|_2)+2\varepsilon$. The resulting sum over stages is bounded by
\[
 \frac{Cb}{\kappa}\sum_{k=0}^K
 \frac{\gamma_k+\rho}{\gamma_k^2}
 \big(b+\log(2z)+\log(\gamma_k/E)\big).
\]
The sums in $1/\gamma_k$ and $1/\gamma_k^2$ are geometric and dominated by $k=K$, which proves the stated cost.
\end{proof}

\paragraph{The policy.}
Run \cref{alg:finite} with the present $F$ and $L$, centres in $\mathbb R^b$ and the calibration of \cref{lem:rectcenter}. As in \cref{fp:interpolation}, the regret of the stopped policy is at most that of a policy that completes every phase and plays $n$ commitment rounds. The origin suffices for $z=n\varepsilon/H\le1$, so take $z>1$.

\paragraph{Signed measurements and masking.}
Put $w_j=\|h_j-Wv_j/2\|_2$. As in the proof of \cref{fp:finitep}, conditional on the directions and the centres, $\widehat u_j$ has mean $\theta_ju_j$ and variance $2/(m\varepsilon^2\delta^2)$, with $\theta_j=1$ when $\delta w_j\le\rho/2$. Projection and orthonormality give
\begin{equation}\label{eq:rectbias}
 \mathbb E[\|\widetilde u-u\|_2^2]
 \le\frac{2d}{m\varepsilon^2\delta^2}
   +\sum_{j=1}^d\mathbb E[u_j^2\mathbf 1_{\{\delta w_j>\rho/2\}}].
\end{equation}
In the calibrated case the sum is at most $\|u\|_2^2z^{-2}$ by \cref{lem:rectcenter}. The same lemma and Cauchy--Schwarz give $\kappa\delta\mathbb E[w_j\mathbf 1_{\{\delta w_j>\rho/2\}}]\le C\varepsilon z^{-2}$.

In the random-basis case the event in \eqref{eq:rectbias} is $\|Wv_j\|_2>\rho/\delta$. Write $a=\sqrt{b/d}$. The definition of $F$ implies
\[
 \rho/\delta=zF^2/(n\kappa D)\ge za.
\]
Each column of the basis is uniform on the sphere. If $V$ is such a vector and $P$ projects to a $b$-dimensional subspace containing the row space of $W$, then $\|WV\|_2\le\|PV\|_2$. For $b<d$, representing $V$ as a normalized Gaussian vector gives $\|PV\|_2^2$ a beta distribution with parameters $b/2$ and $(d-b)/2$. For $b=d$ it equals one. The fourth moment of this squared length is
\[
 \mathbb E[\|PV\|_2^8]=\prod_{i=0}^3\frac{b+2i}{d+2i}\le105a^8 .
\]
Thus the masking probability is at most $105z^{-8}$. The coefficient $\langle u,V\rangle$ and the masking event can be dependent. The sphere identity $\mathbb E[\langle u,V\rangle^4]=3\|u\|_2^4/(d(d+2))$ and Cauchy--Schwarz give
\[
 d\,\mathbb E[\langle u,V\rangle^2\mathbf 1_{\{\|WV\|_2>\rho/\delta\}}]
 \le C\|u\|_2^2z^{-4}.
\]
The identity follows from the same beta calculation for a one-dimensional projection. Since $\mathbb E[\|WV\|_2^2]\le a^2$, the expected excess wall cost per measurement is at most $C\kappa\delta a z^{-4}\le C\varepsilon z^{-5}$.
\paragraph{Total regret.}
Each measurement has expected regret at most $C\varepsilon$ by the preceding estimates and the uniform signal bound. The measurement phase costs $Cdm\varepsilon\le C(H+d\varepsilon)$. Conditional on $\widetilde u$, the final calibration bounds the expected excess wall cost of a commitment round by $C\varepsilon z^{-2}$. The quadratic part of its regret is $\varepsilon\|\widetilde u-u\|_2^2/2$. Equation~\eqref{eq:rectbias} therefore bounds the total commitment cost by
\[
 C\left(\frac{nd}{m\varepsilon\delta^2}+n\varepsilon z^{-2}\right)
 \le C(H+H/z).
\]
The final calibration costs at most $Cb(b+\log(2z))/\varepsilon$. This is at most $CH$ because $H^2/n\ge d^2\ge b^2$ and $\log(2z)/z$ is bounded. In the calibrated case the $d$ additional calls cost at most $Cdb(b+\log(2z))\delta/\varepsilon$. Here $H=L$ satisfies $H^3\ge d^2b^2n^{3/2}$, so $db^2\delta/\varepsilon\le H/z$. The $d$ additional calls therefore cost at most $CH\log(2z)/z\le CH$. This completes the proof of the first bound.

For the second policy, put $s=\varepsilon\sqrt n\ge\max\{d,b^2\}$ and use the calibrated case with $\delta=1$ and $z=s/d$. Its measurements and commitment cost $CD$. All calibrations together cost at most $Cdb(b+\log(2s/d))/\varepsilon\le CD$, using $b\le\sqrt s$ and $\log(2s)\le C\sqrt s$. If $b^2\le d$, the origin covers $s<d$ and this policy covers $s\ge d$. The lower bound in this case is \cref{lem:sign}.

\section{Dense probes for wall exponents between one and two}\label{app:dense-power}
Put $a=d^{1/p-1/2}$ for $1<p<2$. Displacing one coordinate at a time costs $d^{1+2/p}=a^2d^2$ queries at fixed accuracy, and displacing all coordinates at once reduces this to order $d^2$.

\begin{theorem}[Power walls below the Euclidean exponent]\label{thm:dense-power}
For $d\ge4$, $n\ge1$, $1<p<2$ and the scales in \eqref{eq:model}, put $D=d\sqrt n$, $F=\max\{D,\sqrt{\kappa d a}\,n^{3/4}\}$ and $L=d^{4/3}\sqrt n$. Then $V_n^{(p)}(d,\varepsilon,\kappa)\le C_p\min\{n\varepsilon,F,L\}$. The worst case over known signal scales has minimax regret of order $\min\{n\kappa,F,L\}$.
\end{theorem}

\paragraph{A stage of dense probing.}
Fix $\|x\|_2\le1/2$, $c=Wx$, $\|h\|_2\le1/2$ and a radius $0<\gamma\le a/2$. Assume $e=h-c$ satisfies $\|e\|_p\le\gamma$. Let $J$ be the smallest power of two at least $d$, and let $S$ consist of the first $d$ columns of a $J\times J$ Hadamard matrix, so that $S^\top S=JI_d$. Let $\tau=2\gamma+2\rho$ and $t=\tau/d^{1/p}$, so every probe offset $tS_l$ has $\ell_p$ norm $\tau$. At each $(x,h\pm t S_l)$ take $m$ observations and divide their means by $\kappa$. All output coordinates are feasible, since $t\le(a+2\rho)/d^{1/p}\le d^{-1/2}+1/4$. The distances $\Delta_{l,\pm}=\|e\pm tS_l\|_p$ lie in $[\tau-\gamma,\tau+\gamma]\subseteq[\tau/2,3\tau/2]$ and are at least $2\rho$. Every scaled mean is $\Delta_{l,\pm}+\eta_{l,\pm}$ with independent noise $\eta_{l,\pm}\sim\mathcal N(0,1/(m\kappa^2))$.

Recall from \cref{sec:technique} that $\Delta_{l,+}^p-\Delta_{l,-}^p=\sum_i S_{li}\psi_t(e_i)$ with $\psi_t(s)=|s+t|^p-|s-t|^p$, applied coordinatewise to vectors. Let $\varphi(s)=s^p$ on $[\tau/2,3\tau/2]$ and extend it on each side by its tangent line at the endpoint. Then $\varphi$ is Lipschitz with constant $C_p\tau^{p-1}$ and its derivative is Lipschitz with constant $C_p\tau^{p-2}$. Let $\zeta_l$ be the difference of $\varphi$ at the two scaled means of row $l$. The estimate of $\psi_t(e)$ is $\widehat\psi=S^\top\zeta/J$.

\paragraph{Bias and fluctuations.}
Write $r=p/(p-1)$ and let $\nu\ge r$. Conditional on a history with $\|h-c\|_p\le\gamma$, for every coordinate $i$,
\begin{equation}\label{eq:dense-moment}
 \left(\mathbb E[|\widehat\psi_i-\psi_t(e_i)|^\nu]\right)^{1/\nu}
 \le C_p\left(\frac{\tau^{p-2}}{m\kappa^2}
       +\frac{\tau^{p-1}\sqrt\nu}{\kappa\sqrt{mJ}}\right).
\end{equation}
The first term bounds the bias. Taylor's formula bounds the bias of one power by $C_p\tau^{p-2}\mathbb E[\eta_{l,\pm}^2]$, and for each sign the absolute weights $|S_{li}|/J$ sum to one. The second term bounds the fluctuations. If $X=\varphi(\Delta_{l,\pm}+\eta)$ and $X'$ is an independent copy with noise $\eta'$, Jensen's inequality and symmetry give
\[
 \mathbb E[\exp(\lambda(X-\mathbb E[X]))]
 \le\mathbb E[\cosh(\lambda(X-X'))]
 \le\mathbb E[\cosh(\lambda C_p \tau^{p-1}(\eta-\eta'))].
\]
The last expectation is the Gaussian moment generating function of a variable of variance $2C_p^2\tau^{2p-2}/(m\kappa^2)$. Multiplying the bounds for the $2J$ independent weighted terms of $\widehat\psi_i$, then integrating the Gaussian tail, proves \eqref{eq:dense-moment}.

\paragraph{Stability of the inverse.}
Set $\widehat e_i=\psi_t^{-1}(\widehat\psi_i)$. The inverse exists on all of $\mathbb R$ because $\psi_t$ is odd, strictly increasing and unbounded, with $|\psi_t(s)|$ asymptotic to $2pt|s|^{p-1}$. Let the updated centre $h'$ be an $\ell_p$-closest point to $h-\widehat e$ in the intersection of $\{v:\|v\|_2\le1/2\}$ and $\{v:\|v-h\|_p\le\gamma\}$, a convex set containing $h$ and $c$. For every real $s$,
\[
 \psi_t'(s)=p(p-1)\int_{s-t}^{s+t}|w|^{p-2}\,dw
 \ge 2p(p-1)t^{p-1}(1+|s|/t)^{p-2}.
\]
The integral is finite at zero for $p>1$. The mean-value bound along each interval between $e_i$ and $\widehat e_i$, followed by H\"older's inequality with $1/p=1/r+(2-p)/p$, gives, for $X=\|\widehat e-e\|_p$,
\begin{align*}
 X&\le C_p t^{1-p}\|\widehat\psi-\psi_t(e)\|_r
 \left\|\mathbf 1+(|e|+|\widehat e|)/t\right\|_p^{2-p} \\
 &\le C_p t^{1-p}\|\widehat\psi-\psi_t(e)\|_r d^{(2-p)/p}(2+X/\tau)^{2-p}.
\end{align*}
Here $2\gamma\le\tau=td^{1/p}$ and $\|\widehat e\|_p\le\gamma+X$. If the factor multiplying $(2+X/\tau)^{2-p}$ is at most $\gamma/10$, then $X\le(\gamma/10)(2+X/\gamma)$, hence $X\le 2\gamma/9$. Projection gives $\|h'-c\|_p\le2X\le\gamma/2$.

For a stage failure probability $0<\beta\le1/2$, choose
\[
 \nu=r+\log(1/\beta),\qquad m=\left\lceil\frac{C'_p d \nu}{(\kappa\gamma)^2}\right\rceil .
\]
Because $J\ge d$ and $\tau\ge\gamma$, the right side of \eqref{eq:dense-moment} is at most $C_p (C'_p)^{-1/2}t^{p-1}\gamma d^{-1/p}$. The triangle inequality in $L^{\nu/r}$ bounds $(\mathbb E[\|\widehat\psi-\psi_t(e)\|_r^\nu])^{1/\nu}$ by $d^{1/r}$ times this quantity. Markov's inequality at $\exp(1)$ times the moment bound has failure probability at most $\beta$. Since $(2-p)/p+1/r-1/p=0$, a large enough $C'_p$ guarantees $\|h'-c\|_p\le\gamma/2$ on this event. Every update satisfies $\|h'-h\|_p\le\gamma$.

\paragraph{Calibration and regret.}
Start at $h=0$ with $\gamma_0=a/2$, which bounds $\|Wx\|_p$. Return zero for $E\ge\gamma_0$. Otherwise halve $\gamma_k$ after each stage and end after the first $k$ with $\gamma_k\le2E$. Use $\beta_k=z^{-2}(E/\gamma_k)^4/4$ at confidence parameter $z\ge1$. As in \cref{lem:rectcenter}, the failure probability is at most $z^{-2}$, the truncated second moment is at most $6E^2 z^{-2}$, and $\mathbb E[\|h-c\|_p]\le C\gamma_k$ at stage $k$. Each probe then has expected regret at most $C\kappa(\gamma_k+\rho)$. Since $J<2d$, the regret of the calibration is at most
\[
 C_p\frac{d^2(E+\rho)\log(2z)}{\kappa E^2}.
\]
The ceilings in $m$ change only the constant since $\kappa\gamma_k\le1$.

Run \cref{alg:finite} with the present $F$, $L$ and calibration, and with $v_j=\mathbf e_j$ in both cases. When $H=F$ and $z>1$, no measurement is masked, since $\|Wv_j\|_p\le a$ and $\rho/\delta=zF^2/(n\kappa D)\ge za$. As in the proof of \cref{fp:finitep}, the measurements and commitment cost at most $C_p(H+H/z)$. The final calibration costs at most $C_pd^2\log(2z)/\varepsilon\le C_pH$, since $H\ge D$. When $H=L<F$, $\delta=d^{-1/3}$ and the $d$ directional calibrations cost at most $C_p d^3\delta\log(2z)/\varepsilon=C_p H\log(2z)/z$. The lower bound is \eqref{eq:section-envelope} with $\mathcal Y=\mathbb R^d$.

\section{Upper bound for the absolute-value wall}
\label{fp:one}
For $p=1$ let $a=\sqrt d$, $D=d\sqrt n$, $F=\max\{D,\sqrt{\kappa da}\,n^{3/4}\}$ and $L=d^{4/3}\sqrt n$.
\begin{theorem}[Absolute-value walls]\label{fp:one-thm}
For $d\ge4$, $n\ge1$ and the scales in \eqref{eq:model}, the fixed-scale upper bound is
\[
 V_n^{(1)}(d,\varepsilon,\kappa)\le C\min\{n\varepsilon,F,L\}.
\]
Taking the worst case over known admissible signal scales gives the rate $\min\{n\kappa,F,L\}$.
\end{theorem}
A dense probe measures a sum over all coordinates, and each term is clipped at the probe offset. The estimate of one coordinate is therefore accurate whenever its own error is small, for any errors in the other coordinates. The proof bounds each coordinate separately and sums the second moments.

\paragraph{Three probe radii.}
Fix $\|x\|_2\le1/2$, write $c=Wx$, and let $J$ be the least power of two at least $d+1$. Let $S$ consist of $d$ nonconstant columns of the $J\times J$ Walsh matrix. These columns are orthogonal to each other and to the constant column, so $S^\top S=JI_d$ and $S^\top\mathbf 1=0$. At stage radius $0<\gamma\le1/2$, set $t=\max\{\gamma,5\rho/d\}$ and probe $(x,h+s S_l)$ at $s=t,2t,3t$ for each row $S_l$. We maintain $h\in[-1/2,1/2]^d$. All probes are feasible since $t\le1/2$ for $d\ge4$. For $e=h-c$,
\[
 \|e+s S_l\|_1
 =\sum_i\max\{s,|e_i|\}
   +\sum_i S_{li}\,[e_i]_{[-s,s]},
\]
where $[\cdot]_{[-s,s]}$ denotes clipping. Two points from distinct radii have $\ell_1$ distance at least $dt\ge5\rho$. Hence at most one radius has a probe within distance $2\rho$ of $c$. At each of the other two radii every observation has mean equal to the wall height. If $\overline Y_s\in\mathbb R^J$ collects the averages of $m$ observations per row, then for either of these two radii
\[
 (J\kappa)^{-1} S^\top\overline Y_s
   =[e]_{[-s,s]}+G_s,\qquad
 G_s\sim\mathcal N(0,(Jm\kappa^2)^{-1}I),
\]
because $S^\top\mathbf 1=0$ cancels the first sum. For each $i$ take the median of the three estimates of $e_i$, clip it to $[-\gamma,\gamma]$, subtract it from $h_i$, and clip the result to $[-1/2,1/2]$. Each coordinate therefore moves by at most $\gamma$. If $|e_i|\le\gamma$, the estimates from these two radii have mean $e_i$. Conditional on the past, Gaussian tails and a union bound over these two estimates show that the new error in coordinate $i$ is at most $\gamma/2$ with probability at least $1-\beta$, for
\[
 m=\left\lceil\frac{8\log(4/\beta)}{J\kappa^2\gamma^2}\right\rceil .
\]

\paragraph{A sum of coordinate errors.}
For a target accuracy $E\ge d/2$ return zero. For $0<E<d/2$, take $h_0=0$, $E'=E/(2d)$ and $\gamma_k=2^{-k-1}$. End after the first stage $K$ with $\gamma_K\le2E'$. Use $\beta_k=\tfrac12 z^{-4}(E'/\gamma_k)^4$ for confidence $z\ge1$. If coordinate $i$ never fails, its final absolute error is at most $E'$. Its first failure at $k$ has probability at most $\beta_k$ and leaves a final absolute error at most $3\gamma_k$ by the step bound. Write $X_i$ for the final absolute error multiplied by the indicator of any failure of coordinate $i$. Since $\gamma_k\ge2^{K-k}E'$,
\[
 \mathbb E[X_i^2]\le9\sum_{k=0}^{K}\gamma_k^2\beta_k\le6E'^2z^{-4}.
\]
Thus $w=\|h_{K+1}-c\|_1\le E/2+\sum_i X_i$, and $\mathbb E[(\sum_i X_i)^2]\le d\sum_i\mathbb E[X_i^2]\le(3/2)E^2z^{-4}$. On $\{w>E\}$ we have $w\le2\sum_iX_i$, giving
\[
 \Pr[w>E]\le6z^{-4},\qquad
 \mathbb E[w^2\mathbf 1_{\{w>E\}}]\le6E^2z^{-4}.
\]
Likewise $\mathbb E[|h_{k,i}-c_i|]\le\gamma_k+3\sum_{j<k}\gamma_j\beta_j\le C\gamma_k$. A stage probe therefore costs at most $C\kappa(d\gamma_k+\rho)$ in expectation. The number of probes at stage $k$ is $3Jm\le C\log(4/\beta_k)/(\kappa\gamma_k)^2$, since $J\le2(d+1)$ and $\kappa\le(3d+\sqrt d)^{-1}$. Here $\gamma_K\in[E',2E']$ and $\log(4/\beta_k)\le C(\log(2z)+K-k+1)$, so the sums in $1/\gamma_k$ and $1/\gamma_k^2$ are geometric. The regret of the calibration is at most
\[
 C\frac{d^2(E+\rho)\log(2z)}{\kappa E^2}.
\]

\paragraph{Proof of \cref{fp:one-thm}.}
The tail bounds and the calibration regret have the form used in \cref{app:dense-power}, and the policy and its analysis carry over with $a=\sqrt d$. In particular $\|Wv_j\|_1\le\sqrt d$ and $\rho/\delta\ge z\sqrt d$ when $H=F$, so no measurement is masked. The lower bound is \eqref{eq:section-envelope}. \hfill$\square$

\section{Cube wall: block tests and unknown scales}\label{app:cube}

Throughout this section the wall is the sup norm. All upper bounds allow the noise law to depend on past observations and the current action. If $\mathcal F_{t-1}$ contains the history and the randomization used to select $A_t$, we require only
\[
 \mathbb E[\xi_t\mid\mathcal F_{t-1}]=0,\qquad
 \mathbb E[\xi_t^2\mid\mathcal F_{t-1}]\le1.
\]
All conditional risk bounds below hold for every admissible continuation of the noise process. Independent standard Gaussian noise is an admissible choice for the lower bounds.

\begin{theorem}[Cube wall and scale information]\label{th:cube}
For $d\ge4$, $n\ge1$, $0<\kappa\le1/4$ and $0<\varepsilon\le\kappa/8$,
\[
 V_n^{(\infty)}(d,\varepsilon,\kappa)\asymp\min\{n\varepsilon,d\sqrt n\}.
\]
The upper bound requires only $\varepsilon$. With both scales unknown the minimax rate over admissible pairs is $\min\{n,d\sqrt n\}$. For known $\kappa$, no policy unaware of $\varepsilon$ attains the fixed-scale bound uniformly in $\varepsilon$ and $n$.
\end{theorem}

\subsection{The cost of resolving the target}\label{app:cubelb}

\begin{lemma}[Sign testing]\label{lem:sign}
For any wall norm and known $W=0$, the minimax regret under standard Gaussian noise is at least $\min\{n\varepsilon,d\sqrt n\}/64$.
\end{lemma}
\begin{proof}

Set $W=0$ and $u=a\sigma$ for a uniform sign vector $\sigma$, where $a^2=\tfrac14\min\{d^{-1},(\varepsilon\sqrt n)^{-1}\}$. Let $R$ be the Bayes regret of any policy and $P_\sigma$ its transcript law. Every action has excess loss at least $\varepsilon\|x-u\|_2^2/2$. Flipping sign $i$ to form $\sigma^{(i)}$ changes the mean loss by at most $2\varepsilon a|x_i|$ since the maximum is $1$-Lipschitz in the signal. The chain rule for relative entropy and $\|x_t\|_2^2\le2\|x_t-u\|_2^2+2da^2$ give
\[
 \overline{\mathrm{KL}}:=\frac1d\sum_i\mathbb E_\sigma[
 \mathrm{KL}(P_\sigma\|P_{\sigma^{(i)}})]
 \le\frac{2\varepsilon^2a^2}d\sum_t\mathbb E[\|x_t\|_2^2]
 \le\frac{8\varepsilon a^2 R}{d}+4n\varepsilon^2a^4 .
\]
If $R<n\varepsilon da^2/16$, then $\overline{\mathrm{KL}}<9/32$. At each $t$, the sign of $x_{t,i}$ is a test for $\sigma_i$, with a fixed rule for ties. Pairing sign vectors, the mean error over $i,\sigma$ is at least $(1-\sqrt{\overline{\mathrm{KL}}/2})/2\ge5/16$ by the total variation testing bound, Pinsker's inequality and Jensen's inequality. Each wrong sign contributes at least $a^2$ to the squared target error. Thus $R\ge5n\varepsilon da^2/32$, a contradiction.
\end{proof}

\subsection{Calibration by block tests}\label{app:group}

Fix an input $x$ with $\|x\|_2\le1/2$, chosen from the past, and set $c=Wx$. Start with $0<\gamma\le1/2$, $\|h-c\|_\infty\le\gamma$ and $h\in[-1/2,1/2]^d$. The learner uses an estimate $0\le\bar\rho\le1/8$ of $\rho$, with $\bar\rho\ge\rho$ or $\gamma\ge\rho$. For a nonempty block $\mathcal B\subseteq[d]$ take proposed values with $|\bar h_i-h_i|\le\gamma$ and $|\bar h_i|\le1/2$ on $\mathcal B$. Write $t=4\gamma+2\bar\rho$. Put $y_i^\pm=\bar h_i\pm t$ on $\mathcal B$ and $y_i^\pm=h_i$ on its complement. Then
\begin{align}
 f(x,y^\pm)&=\kappa\big(t+\max_{i\in\mathcal B}\{\pm(\bar h_i-c_i)\}\big),\label{eq:cubeprobe}\\
 \max\{f(x,y^+),f(x,y^-)\}&=\kappa\big(t+\max_{i\in\mathcal B}|\bar h_i-c_i|\big).\nonumber
\end{align}
Indeed every displaced coordinate has absolute residual at least $2\gamma+2\bar\rho\ge2\rho$, and the others have residual at most $\gamma$. The probes have sup norm at most $11/4$. For $0\le\lambda\le1/8$, the reference action $(0,(t+\lambda)\mathbf e_1)$ is feasible and has mean $\kappa(t+\lambda)$. Comparing the block probes with this action tests whether the block error exceeds $\lambda$.

\paragraph{Mean estimates.}
The noise has only a second moment, so means are estimated by a median of averages. For $0<\eta\le1$ let $\mathsf M(\eta,\alpha)$ denote an estimate of the mean of one action with error at most $\eta$ except with conditional probability $\alpha$. Take the smallest odd integer $r\ge\log_2(1/\alpha)$, form $r$ consecutive batches of $\lceil16/\eta^2\rceil$ plays, and return the median of the batch averages. By orthogonality of martingale differences and Chebyshev's inequality, each batch fails with conditional probability at most $1/16$. By iterated conditioning, the median fails with probability at most $2^r16^{-r/2}=2^{-r}$. The estimate uses at most $C\eta^{-2}\log(2/\alpha)$ plays.

\paragraph{The tree of tests.}
Let $\kappa'$ be an estimate of $\kappa$ with $0.95\kappa\le\kappa'\le1.05\kappa$. Pad the coordinates to a complete binary tree of height $j_{\max}=\lceil\log_2 d\rceil$, ignoring empty blocks. A node of height $j$ has error bound $\lambda_j$, acceptance threshold $\bar\lambda_j$ and failure probability $\alpha_j$, where
\[
 \lambda_0=\gamma/8,\quad \lambda_j=\lambda_{j-1}+\gamma/(32j^2),\quad
 \bar\lambda_j=(\lambda_{j-1}+\lambda_j)/2,\quad \alpha_j=2^{-j}/32 .
\]
At a leaf $i$, estimate the two means in \eqref{eq:cubeprobe} for $\mathcal B=\{i\}$ and $\bar h_i=h_i$, each by $\mathsf M(\kappa'\gamma/32,\alpha_0/2)$. Their difference divided by $2\kappa'$ estimates $h_i-c_i$. Subtract it from $h_i$ and clip the result to $[h_i-\gamma,h_i+\gamma]\cap[-1/2,1/2]$. If both estimates satisfy their tolerances, the error is at most $(|1-\kappa/\kappa'|+1/32)\gamma<\lambda_0$. At a node of height $j\ge1$, run its nonempty children and merge their proposed values. Estimate the two block means and the reference mean at $\lambda=\bar\lambda_j$, each by $\mathsf M(\kappa'\gamma/(256j^2),\alpha_j/12)$. Accept when the larger block estimate is at most the reference estimate. Otherwise repeat the attempt, including both children.

We show by induction that a node of height $j$ returns a block error at most $\lambda_j$ except with conditional probability $\alpha_j$. The probability that one of the three estimates fails is at most $\alpha_j/4$. When all three satisfy their tolerances, the test accepts an error at most $\lambda_{j-1}$ and rejects an error exceeding $\lambda_j$, by \eqref{eq:cubeprobe} and $2\kappa'\gamma/(256j^2)<\kappa(\lambda_j-\lambda_{j-1})/2$. Thus each attempt is rejected with conditional probability at most $\alpha_j'=2\alpha_{j-1}+\alpha_j/4$, and accepts an error exceeding $\lambda_j$ with conditional probability at most $\alpha_j/4$. Summing over attempts gives an error probability at most $\alpha_j/(4(1-\alpha_j'))\le\alpha_j$.

Let $\nu_0$ be the number of plays at a leaf, and let $m_j$ be the number of plays used by the three estimates in one attempt at height $j$. The number of attempts has a geometric tail with ratio $\alpha_j'$, so the conditional expected number of plays at height $j$ is at most $\nu_j=(2\nu_{j-1}+m_j)/(1-\alpha_j')$. Since $\prod_{j\ge1}(1-\alpha_j')^{-1}<\infty$, $m_j\le Cj^4(j+1)/(\kappa'\gamma)^2$ and $2^{j_{\max}}<2d$, unrolling gives $\nu_{j_{\max}}\le Cd/(\kappa'\gamma)^2$. Also $\lambda_{j_{\max}}<\gamma/4$. Stop the tree after $\lceil32\nu_{j_{\max}}\rceil$ plays, returning $h$ if it is unfinished. By Markov's inequality the returned error exceeds $\gamma/4$ with conditional probability at most $1/16$. Clipping bounds the change in each coordinate by $\gamma$ for every initial centre.

\paragraph{Calibration in stages.}
For target accuracy $0<E<1/2$ and $z\ge1$, take $\gamma_k=2^{-k-1}$ and $K=\min\{k:\gamma_k\le4E\}$. Start at $h_0=0$. At stage $k=0,\ldots,K$ let $h_{k+1}$ be the coordinatewise median of the outputs of successive runs of the stopped tree at $(h_k,\gamma_k)$. The number of runs is the smallest odd integer at least $\log_2(1/\beta_k)$, where
\[
 \beta_k=\frac{1}{8z^2}(E/\gamma_k)^4 .
\]
Return $h_{K+1}$. For $E\ge1/2$ return $0$. If $\|h_k-c\|_\infty\le\gamma_k$ and $\max\{\bar\rho,\gamma_k\}\ge\rho$, the argument for the median of averages bounds the probability of an error above $\gamma_k/4$ after stage $k$ by $\beta_k$. Without such a failure the next stage starts within its radius. After a first failure at stage $k$, clipping bounds all later errors by $\gamma_k+\sum_{i\ge k}\gamma_i=3\gamma_k$.

Since $\gamma_k\ge2^{K-k}E$, when $\bar\rho\ge\rho$ the final error $w=\|h_{K+1}-c\|_\infty$ satisfies
\begin{equation}
 \Pr[w>E]\le z^{-2},\qquad
 \mathbb E[w^2\mathbf 1_{\{w>E\}}]\le 6 E^2z^{-2}.
 \label{eq:cubetrunc}
\end{equation}
Indeed no failure gives $w\le\gamma_K/4\le E$, and the failures contribute at most $\sum\beta_k$ and $9\sum\gamma_k^2\beta_k$. For general $\bar\rho$, count failures only up to the first stage with $\gamma_k<\rho$. If this stage is reached without a failure, its starting error is at most $\gamma_k$, and all later errors are at most $3\rho$. Earlier failures contribute at most $3\sum\gamma_k\beta_k\le CE$ to any expected error. In particular $\mathbb E[w]\le C(E+\rho)$ and $\mathbb E[\|h_k-c\|_\infty]\le C(\gamma_k+E+\rho)$. These inequalities also hold for $E\ge1/2$.

Stage $k$ uses at most $Cd(\log(2z)+K-k+1)/(\kappa^2\gamma_k^2)$ rounds. Every probe in it is a reference action or has residual at most $5\gamma_k+2\bar\rho+\|h_k-c\|_\infty$, so each round has regret at most $C\kappa(\gamma_k+\bar\rho+\rho+\|h_k-c\|_\infty)$ given the history at the start of the stage. Geometric summation gives
\begin{equation}
 \mathbb E[R_\mathrm{cal}]\le
 C\frac{d\log(2z)(E+\bar\rho+\rho)}{\kappa E^2}.
 \label{eq:cubecost}
\end{equation}

\subsection{From calibration to regret}\label{app:cubect}

Consider estimates $\varepsilon',\kappa'$ of the scales with $0.95\le\kappa'/\kappa\le1.05$ and $d/\sqrt n\le\varepsilon'\le\kappa'/4$. Calibrate with
\[
 \bar\rho=\min\{1/8,2\varepsilon'/\kappa'\},\qquad E=\varepsilon'/(8\kappa'),\qquad z=\varepsilon'\sqrt n/d .
\]
For each $j$ let $h_j$ be the calibrated estimate of $W\mathbf e_j/2$. Play each signed action $\pm(\mathbf e_j/2,h_j)$ for $m=\lceil\sqrt n/\varepsilon'\rceil$ rounds and set $\widehat u_j=-(\bar Y_j^+-\bar Y_j^-)/\varepsilon'$. Then calibrate at $\widetilde u=\Pi_{1/2}(\widehat u)$ and commit to the resulting pair. As in \cref{fp:interpolation}, it suffices to bound the regret of all phases with $n$ commitment rounds. For this analysis the noise after the horizon is standard Gaussian.

Equation~\eqref{eq:cubecost} bounds the $d+1$ calibrations by $Cd^2\log(2z)(1/\varepsilon'+\varepsilon/\varepsilon'^2)\le C(d\sqrt n+n\varepsilon)$. In any measurement or commitment round the expected loss is at most $C(\varepsilon+\varepsilon')$ by the bound on $\mathbb E[w]$. There are $2dm\le2n+2d$ measurements, and $d\le\sqrt n$ by the condition on $\varepsilon'$. Hence
\begin{equation}
 \mathbb E[R]\le C\{d\sqrt n+n(\varepsilon+\varepsilon')\}.
 \label{eq:cuberough}
\end{equation}

If also $0.95\le\varepsilon'/\varepsilon\le1.05$, then $\bar\rho\ge\rho$ and $E\le\rho/7$. Equation~\eqref{eq:cubetrunc} and Cauchy--Schwarz give $\mathbb E[w\mathbf 1_{\{w>E\}}]\le \sqrt6 Ez^{-2}$. The calibration and measurement regret is at most $Cd\sqrt n$. As in the proof of \cref{fp:finitep}, the difference of the two means at direction $j$ is $-\varepsilon\theta_ju_j$ with $\theta_j\in[0,1]$, and $\theta_j=1$ when the calibration error is at most $E$. Conditional on the history before these queries, orthogonality of martingale differences bounds the variance of the difference of sample means by $2/m$. Summing $u_j^2$ times the failure probabilities gives
\[
 \mathbb E[\|\widehat u-u\|_2^2]\le
 \frac{2d}{m\varepsilon'^2}
 +C\|u\|_2^2\big((\varepsilon'/\varepsilon-1)^2+z^{-2}\big).
\]
The commitment regret is at most $n$ times the expected sum of $\varepsilon\|\widetilde u-u\|_2^2/2$ and $\kappa w\mathbf 1_{\{w>E\}}$. Since $n\varepsilon z^{-2}\le Cd\sqrt n$, this proves
\begin{equation}
 \mathbb E[R]\le C d\sqrt n+C n\varepsilon(\varepsilon'/\varepsilon-1)^2 .
 \label{eq:cubefine}
\end{equation}
For known scales, use the origin if $n\varepsilon\le d\sqrt n$ and use \eqref{eq:cubefine} at the true scales otherwise. The origin costs at most $n\varepsilon/8$. Together with the sign lower bound this proves the fixed-scale assertion.

\subsection{Which scale must be known?}\label{app:scales}

The origin has mean $\varepsilon$ and $(0,\mathbf e_1)$ has mean $\kappa$, so each scale can be estimated by repeating one action. Take $n\ge4096$, since the origin suffices for smaller horizons, where $n\le64\sqrt n$. At an action with mean $\mu\in(0,1]$, play until the sum of observations first reaches $\sqrt n$ or $\bar n=\lfloor n/16\rfloor$ plays elapse. If the sum reaches $\sqrt n$ at play $i$, return $\sqrt n/i$, and otherwise return zero. Let $\widehat\mu$ be the median of five successive runs. The expected number of plays is at most of order $\sqrt n/\mu$, so the expected cost is at most of order $\sqrt n$ at every scale. Estimates of both scales fit in the horizon.

\begin{lemma}[Estimation of a scale]\label{lem:pilot}
Conditional on the past, the total number of plays $N_{\mathrm{tot}}$ and the estimate satisfy
\begin{equation}\label{eq:pilot}
\begin{aligned}
 \mu\,\mathbb E[N_{\mathrm{tot}}]&\le C\sqrt n,\\
 \Pr[\widehat\mu\ge\lambda]&\le\min\{1,C/(\sqrt n\lambda)^3\},\quad \lambda\ge2\mu,\\
 \Pr[|\widehat\mu/\mu-1|>\eta]&\le\min\{1,C/(\sqrt n\mu\eta^2)^3\},
 \quad \sqrt n\mu\ge128,\quad 2/\sqrt n\le\eta\le1/2 .
\end{aligned}
\end{equation}
\end{lemma}

\begin{proof}
For the analysis, continue a stopped run with mean-zero noise of variance one up to $\bar n$ plays. For $2\sqrt n/\mu\le i\le\bar n$, the probability of requiring more than $i$ plays is at most $4/(i\mu^2)$ by the variance bound for the partial sum. If $\sqrt n\mu\le1$ the limit $\bar n$ gives the cost bound. Otherwise summation gives expected cost at most $C(\sqrt n+\mu^{-1}(1+\log(\sqrt n\mu)))\le C\sqrt n$. Returning at least $\lambda\ge2\mu$ requires the centred noise sum to reach $\sqrt n/2$ by play $\min\{\bar n,\lfloor\sqrt n/\lambda\rfloor\}$. Doob's maximal inequality for its square bounds this probability by $4/(\sqrt n\lambda)$. For $\lambda=(1+\eta)\mu$ use threshold $\sqrt n\eta/(1+\eta)$ to obtain $C/(\sqrt n\mu\eta^2)$. For a return below $(1-\eta)\mu$, the sum must remain below $\sqrt n$ at play $\lfloor\sqrt n/((1-\eta)\mu)\rfloor\le\bar n$. Its mean exceeds $\sqrt n$ by at least $\sqrt n\eta/(1-\eta)-\mu\ge\sqrt n\eta/(2(1-\eta))$. Chebyshev's inequality again gives $C/(\sqrt n\mu\eta^2)$. For each of the $\binom53$ triples of failed runs, iterated conditioning cubes the one-run bound. A union bound proves \eqref{eq:pilot}.
\end{proof}

\paragraph{Both scales unknown.}
Let $\widehat\kappa$ and $\widehat\varepsilon$ be the estimates from \cref{lem:pilot}. Set $\kappa'=\min\{\widehat\kappa,1/4\}$ and $\varepsilon'=\min\{\widehat\varepsilon,1/32\}$. Clipping preserves the bounds in \eqref{eq:pilot} because the true scales satisfy the same limits. If $\kappa'=0$, $\varepsilon'<d/\sqrt n$ or $\varepsilon'>\kappa'/4$, play the origin. Otherwise use the policy of \cref{app:cubect}. Estimating the scales costs $C\sqrt n$. If $\sqrt n\kappa<128$, every round costs at most $4\kappa$, giving total cost $C\sqrt n$. For $\sqrt n\kappa\ge128$, a slope estimate outside $[0.95\kappa,1.05\kappa]$ contributes at most $4n\kappa\min\{1,C/(\sqrt n\kappa)^3\}\le C\sqrt n$ by \eqref{eq:pilot}. It remains to consider slope estimates in this interval.

For $\sqrt n\varepsilon\le128d$, the origin bound and \eqref{eq:cuberough} give expected cost $Cd\sqrt n$, since integration of the upper tail in \eqref{eq:pilot} gives $\mathbb E[\varepsilon']\le2\varepsilon+C/\sqrt n$. For $\sqrt n\varepsilon>128d$, let $\mathcal E$ be the event $|\varepsilon'/\varepsilon-1|>1/20$. The same bounds suffice on $\mathcal E$ because
\[
 \begin{aligned}
 \mathbb E[(\varepsilon+\varepsilon')\mathbf 1_{\mathcal E}]
 &\le 3\varepsilon\Pr[\mathcal E]+\int_{2\varepsilon}^\infty\Pr[\varepsilon'>\lambda]\,d\lambda\\
 &\le \frac{C}{n^{3/2}\varepsilon^2}\le \frac{C}{\sqrt n}.
 \end{aligned}
\]
On the complement $\mathcal E^c$ the policy calibrates and \eqref{eq:cubefine} applies. Integrating $2\eta\Pr[|\varepsilon'/\varepsilon-1|>\eta]$ up to $1/20$ in \eqref{eq:pilot} gives $\mathbb E[(\varepsilon'/\varepsilon-1)^2\mathbf 1_{\mathcal E^c}]\le4/n+C/(\sqrt n\varepsilon)$, splitting at $\eta=(\sqrt n\varepsilon)^{-1/2}$ when it lies in the interval. Thus the worst-case expected regret is at most $C\min\{n,d\sqrt n\}$. \cref{lem:sign} at $(\varepsilon,\kappa)=(1/32,1/4)$ gives the matching order.

\paragraph{Known signal scale.}
If only $\varepsilon$ is known, play the origin whenever $n\varepsilon\le d\sqrt n$. Otherwise use the same policy with $\kappa'=\min\{\widehat\kappa,1/4\}$ and $\varepsilon'=\varepsilon$. The cases $\sqrt n\kappa<128$ and $\kappa'\notin[0.95\kappa,1.05\kappa]$ and the estimation of $\kappa$ cost $C\sqrt n$ as before. In the remaining case $\varepsilon'\le\kappa'/4$, and \eqref{eq:cubefine} gives $Cd\sqrt n$. This proves the fixed-scale upper bound with an unknown slope.

\paragraph{Known slope.}
For the converse fix $d$, $n$ and $\kappa\le1/4$ with Gaussian noise. Suppose a policy unaware of $\varepsilon$ has expected regret at most $C\min\{n\varepsilon,d\sqrt n\}$ for every $\varepsilon$. Its regret then tends to zero as $\varepsilon\downarrow0$, in particular for $u=0$ and both $W=0$ and $W=I_d$. Extend the model continuously to $\varepsilon=0$. For each $W$ the means at $\varepsilon$ and zero differ by at most $2\varepsilon$, so the relative entropy between the transcript laws is at most $2n\varepsilon^2$. By Pinsker's inequality and bounded losses, the expected regret at $\varepsilon=0$ vanishes for both choices of $W$. This regret equals $\kappa\sum_t\|y_t-Wx_t\|_\infty$. The transcript laws under the two choices are mutually absolutely continuous, because the observation densities are strictly positive and the policy is the same. Consequently $y_t=0$ and $y_t=x_t$ both hold almost surely for every $t$. The policy always plays the origin and incurs $n\varepsilon/8$ at $\|u\|_2=1/2$ for every $\varepsilon$, which contradicts the bound $Cd\sqrt n$ at large $n$.

\section{Query complexity of calibration}\label{app:calib}
This appendix proves \cref{prop:calib}. Write $a=a_p$ and $g=\max\{1,a_p\}$, so that $\mathcal K_p=d^2(a/g)^2$.

\paragraph{Upper bound.}
Run the calibration of \cref{lem:powertrack} for $2\le p<\infty$, of \cref{app:dense-power} for $1<p<2$, of \cref{fp:one} for $p=1$ and of \cref{app:group} with $\kappa'=\kappa$ and $\bar\rho=\rho$ for $p=\infty$, each at input $x_\circ$ with $z=3$. The failure probability is at most $1/9$ in every case. The number of queries is at most a budget fixed in advance, since the trees in \cref{app:group} are stopped after a fixed number of plays. At stage $k$ it is at most $C_p\mathcal K_p(K-k+1)/(\kappa\gamma_k)^2$, and $\gamma_K$ is of order $E$, or of order $E/d$ for $p=1$, where the stage uses at most $C(K-k+1)/(\kappa\gamma_k)^2$ queries. Geometric summation gives $C_p\mathcal K_p/(\kappa E)^2$ in total.

\paragraph{Lower bound.}
Put $v=2x_\circ$ and restrict to $u=0$ and $W=bv^\top$, where $b\in\mathbb R^d$ has independent coordinates with density $\sqrt d\cos^2(\pi\sqrt d\,s/2)$ on $|s|\le1/\sqrt d$. Then $\|W\|_\mathrm{op}=\|b\|_2\le1$ and $Wx_\circ=b/2$. The square root of the prior density is Lipschitz and vanishes at the boundary, and the score of the prior has expected squared norm $\pi^2d^2$. For every $x$ with $\|x\|_2\le1$, replacing $b$ by $b'$ changes the mean loss by at most $\kappa|\langle v,x\rangle|\,\|b-b'\|_p\le\kappa g\|b-b'\|_2$. The gradient of the mean in $b$ therefore has norm at most $\kappa g$, for any choice of inputs.

First consider a procedure with $m$ queries and history $\mathcal H_m$. As in \cref{app:section-information}, the posterior score $S_m$ of $b$ is the prior score plus a martingale whose increments are the noises times these gradients, so $\mathbb E[\|S_m\|_2^2]\le\pi^2d^2+m\kappa^2g^2$. Apply H\"older's inequality, the Sobolev inequality and the volume bound of \cref{app:section-information} to the posterior density of $b$, with $k=d$ and $a_{\mathcal Y}\ge a$. For every $\mathcal H_m$-measurable $b_0$ and every $\tau>0$ this gives
\[
 \Pr[\|b-b_0\|_p\le\tau\mid\mathcal H_m]\le\frac{5\tau^2}{d^2a^2}\,\mathbb E[\|S_m\|_2^2\mid\mathcal H_m].
\]
Taking $b_0=2\widehat c$ and $\tau=2E$ yields
\begin{equation}\label{eq:calib-lower}
 \Pr[\|\widehat c-Wx_\circ\|_p\le E]\le\frac{20E^2}{a^2}\Big(\pi^2+\frac{m\kappa^2g^2}{d^2}\Big).
\end{equation}

Now let the number of queries be a stopping time $N$ with $\mathbb E[N]<\infty$. Stop the procedure after $m$ queries, and play the origin in the remaining rounds if it finishes earlier. Queries at the origin have zero gradient in $b$, so the information term in \eqref{eq:calib-lower} becomes $\kappa^2g^2\,\mathbb E[\min\{N,m\}]/d^2$. The left side is then at least the probability that the original procedure succeeds and $N\le m$. Letting $m\to\infty$ gives \eqref{eq:calib-lower} with $m$ replaced by $\mathbb E[N]$. For $E\le a/32$ the first term on the right is at most $20\pi^2/32^2<1/5$. Success probability at least $2/3$ therefore requires
\[
 \mathbb E[N]\ge\frac{2/3-1/5}{20}\cdot\frac{d^2a^2}{g^2(\kappa E)^2}\ge\frac{\mathcal K_p}{50(\kappa E)^2}.
\]
The worst case over $(W,u)$ is at least this average over the prior. \hfill$\square$

\section{Walls on the Euclidean ball}\label{app:ball}
This appendix proves \cref{prop:ball}. Here $\kappa=1/4$, $\varepsilon=d^{4/3}/(8\sqrt n)$, and the condition on $n$ gives $\rho=\varepsilon/\kappa\le d^{-1/3}/8$. On the unit ball $\|y-Wx\|_p\le\|y\|_2+\|x\|_2\le\sqrt2$ for $p\in\{2,\infty\}$, so the wall is in $[0,1]$ and $\sqrt2\kappa$-Lipschitz. The signal is at most $2\varepsilon$ and $3\varepsilon/2$-Lipschitz. The minimizer $(u,Wu)$ has squared norm at most $1/2$ and is feasible, and the regret decomposition of \cref{sec:model} is unchanged.

\paragraph{Lower bounds and the Euclidean wall.}
As noted at the start of \cref{app:section-information}, the lower bound in \eqref{eq:linear-section} holds for this action set and slope. The upper bound holds because the origin is feasible. For $p=2$ and $\mathcal Y=\mathbb R^d$ we have $g_{\mathcal Y}=1$, $a_{\mathcal Y}\ge1$ and $H_{\mathcal Y}\ge d^{4/3}$, and $n\ge16d^{10/3}$ gives $d^{4/3}n^{-1/2}\le\min\{\kappa,\sqrt{\kappa d}\,n^{-1/4}\}$. Thus $\varepsilon\le\varepsilon_{\mathcal Y}$ and the minimax regret lies between $n\varepsilon/2220$ and $n\varepsilon/8$, which are of order $d^{4/3}\sqrt n$. For the sup norm, the proof of \cref{lem:sign} uses only $W=0$ and the feasibility of $(u,0)$. It gives the lower bound $\min\{n\varepsilon,D\}/64\ge D/512$ with $D=d\sqrt n$, since $n\varepsilon/D=d^{1/3}/8\ge1/8$.

\paragraph{Calibration inside the ball.}
It remains to attain order $D$ for the sup norm. Fix $x$ with $\|x\|_2\le1/2$, chosen from the past, and put $c=Wx$, $E=\rho/2$ and $z\ge1$. Start at $h_0=0$, let $\gamma_k=2^{-k-1}$ and $K=\min\{k:\gamma_k\le2E\}$, and at stage $k=0,\ldots,K$ set
\[
 t_k=\frac{\gamma_k}2+2\rho,\qquad
 \beta_k=\frac1{2z^2}\Big(\frac E{\gamma_k}\Big)^4,\qquad
 m_k=\Big\lceil\frac{256\log(2d/\beta_k)}{(\kappa\gamma_k)^2}\Big\rceil .
\]
For each $i$ take $m_k$ observations at each of the two actions $(x/4,\ h_k/4\pm t_k\mathbf e_i)$. Every centre satisfies $\|h_k\|_2\le1/2$ and $t_k\le1/2$, so these actions have squared norm at most $(1/8)^2+(5/8)^2<1$.

Write $e=h_k-c$ and suppose $\|e\|_\infty\le\gamma_k$. The output residual at the probes is $e/4\pm t_k\mathbf e_i$. Its $i$th coordinate has absolute value at least $\gamma_k/4+2\rho$ and the others at most $\gamma_k/4$, so the two means are $\kappa(t_k\pm e_i/4)$. The difference of the two sample means times $2/\kappa$ is then an unbiased estimate $\widehat e_i$ of $e_i$ with variance $8/(m_k\kappa^2)$. Gaussian tails and a union bound over $i$ give $\|\widehat e-e\|_\infty\le\gamma_k/4$ with conditional probability at least $1-\beta_k$. For the update, let $h'_i$ be the point closest to zero in
\[
 [h_{k,i}-\gamma_k,\,h_{k,i}+\gamma_k]\cap[h_{k,i}-\widehat e_i-\gamma_k/4,\,h_{k,i}-\widehat e_i+\gamma_k/4].
\]
Set $h_{k+1}=h'$ if all these intervals are nonempty and $\|h'\|_2\le1/2$, and $h_{k+1}=h_k$ otherwise. When the estimate is accurate, each interval contains $c_i$. Hence $\|h'\|_2\le\|c\|_2\le1/2$ and $\|h'-c\|_\infty\le\gamma_k/2$. Every update moves each coordinate by at most $\gamma_k$.

Let $w=\|h_{K+1}-c\|_\infty$. The accounting of first failures in \cref{lem:rectcenter} applies with these $\gamma_k$ and $\beta_k$ and gives
\begin{equation}\label{eq:ball-track}
 \Pr[w>E]\le z^{-2},\qquad \mathbb E[w^2\mathbf 1_{\{w>E\}}]\le6E^2z^{-2},\qquad
 \mathbb E[\|h_k-c\|_\infty]\le2\gamma_k .
\end{equation}
Each probe has expected regret at most $C\kappa(\gamma_k+\rho)$, and stage $k$ has $2dm_k$ probes with $\log(2d/\beta_k)\le C(\log(2dz)+K-k)$. Geometric summation with $E=\rho/2$ bounds the regret of one calibration by $Cd\log(2dz)/\varepsilon$.

\paragraph{Regret for the sup norm.}
Put $z=n\varepsilon/D=d^{1/3}/8$. If $z\le1$, the origin costs at most $D/8$. For $z>1$, calibrate at $\mathbf e_j/2$ for $j=1,\ldots,d$ to obtain $h_j$, play $\pm(\mathbf e_j/2,h_j)$ for $m=\lceil\sqrt n/\varepsilon\rceil$ rounds per sign, form $\widetilde u$ as in \cref{alg:finite} with $\delta=1$, calibrate at $\widetilde u$ and commit to the resulting pair. All these actions have squared norm at most $1/2$. The $d+1$ calibrations cost at most
\[
 C\frac{d^2\log(2dz)}{\varepsilon}=CD\,\frac{\log(2dz)}z\le C'D ,
\]
because $d=(8z)^3$ makes $\log(2dz)/z=\log(1024z^4)/z$ bounded for $z\ge1$. By \eqref{eq:ball-track} and the argument in the proof of \cref{fp:finitep}, $\widehat u_j$ has conditional mean $\theta_ju_j$ with $\theta_j=1$ when the $j$th calibration error is at most $E$, and
\[
 \mathbb E[\|\widetilde u-u\|_2^2]\le\frac{2d}{m\varepsilon^2}+\frac{\|u\|_2^2}{z^2}.
\]
The same argument bounds the measurements by $Cdm\varepsilon\le CD$ and $n$ commitment rounds by $C(D+n\varepsilon z^{-2})\le CD$, since $n\varepsilon=zD$. This proves the upper bound. \hfill$\square$

\section{Walls with two weight levels}\label{app:weighted}
Let the wall be $\kappa\|\Lambda(y-Wx)\|_2$, where $\Lambda$ is diagonal with $\lambda_i=1$ for $i\le b$ and $\lambda_i=\lambda\in(0,1)$ for $i>b$, and let $\kappa\le(3\sqrt{b+\lambda^2(d-b)}+1)^{-1}$.

\begin{proposition}[Two weight levels]\label{prop:weighted}
Let $d\ge4$, $1\le b<d$ and $n\ge1$. Up to universal constants, the minimax regret at the worst revealed $0<\varepsilon\le\kappa/8$ is $\min\{n\kappa,G\}$, where
\[
 G=\max\big\{D,\ \min\{\sqrt\kappa\,(db)^{1/4}n^{3/4},\,(db)^{2/3}\sqrt n\},\ \min\{\sqrt{\kappa\lambda}\,d^{1/2}n^{3/4},\,d^{4/3}\sqrt n\}\big\}.
\]
At every admissible signal scale, $V_n\le C\min\{n\varepsilon,G\}$.
\end{proposition}

The lower bound applies \cref{prop:section} to coordinate blocks on which the wall is round. The matching policies calibrate only the heavy block as long as the light coordinates move a query by less than the tube thickness. Write $N(z)=\|\Lambda z\|_2$, and write $z_{\mathrm H}$ and $z_{\mathrm L}$ for the restrictions of $z\in\mathbb R^d$ to the $b$ heavy and the $d-b$ light coordinates. On the action set $\|\Lambda y\|_2\le3\sqrt{b+\lambda^2(d-b)}$ and $\|\Lambda Wx\|_2\le1$, so the slope bound keeps the loss in $[0,1]$. Since $N\le\|\cdot\|_2$, the loss is $1$-Lipschitz. Put
\[
 \psi_1=\sqrt\kappa\,(db)^{1/4}n^{3/4},\qquad \ell_1=(db)^{2/3}\sqrt n,\qquad
 \psi_2=\sqrt{\kappa\lambda}\,d^{1/2}n^{3/4},\qquad \ell_2=d^{4/3}\sqrt n,
\]
so that $G=\max\{D,\min\{\psi_1,\ell_1\},\min\{\psi_2,\ell_2\}\}$, as in \cref{prop:weighted}.

\paragraph{Lower bound.}
On the span of a $k$-dimensional block of coordinates of equal weight $\theta$, the unit ball of $N$ is a Euclidean ball of radius $1/\theta$. Hence $g_{\mathcal Y}=\theta$ in \eqref{eq:section-parameters}. Restricting the integral that defines $\Gamma(1+t)$ to $(t,\infty)$ gives $\Gamma(1+t)\ge t^te^{-t}$, so $\operatorname{vol}(B_2^k)\le(2\pi e/k)^{k/2}$ and $v_{\mathcal Y}^2\le2\pi e/(k\theta^2)$. Therefore
\[
 a_{\mathcal Y}^2\ge\frac{2e}\pi\,\theta^2\,\frac kd,\qquad
 H_{\mathcal Y}^3\ge\frac{2e}\pi\,d^2k^2 .
\]
The heavy block has $k=b$ and $\theta=1$. If $b\ge4$, the second term of \eqref{eq:section-envelope} is then at least $\min\{n\kappa,\psi_1,\ell_1\}$. For the light term, take the light block if $d-b\ge d/2$ and the heavy block otherwise. The chosen block has $k\ge d/2$ and $\theta\ge\lambda$. If $k\ge4$, the same term is at least $\frac34\min\{n\kappa,\psi_2,\ell_2\}$, since $(e/\pi)^{1/4}$ and $(e/(2\pi))^{1/3}$ exceed $3/4$. If $b\le3$, then $\ell_1\le2D$. If $d\le7$, then $\ell_2\le2D$. In these cases the first term of \eqref{eq:section-envelope}, which comes from \cref{lem:sign}, covers the corresponding minimum up to a factor two. Hence the minimax regret at the worst revealed scale is at least $\min\{n\kappa,G\}/C$.

\paragraph{Calibration in the weighted norm.}
Let $J$ be either the heavy block or all coordinates, with $j=|J|$. The coordinates outside $J$ are kept at output zero, and $\Lambda_J$ denotes the restriction of $\Lambda$ to $J$.

\begin{lemma}[Calibration for two weight levels]\label{lem:weightcal}
Fix $\|x\|_2\le1/2$ and write $c=Wx$. Let $\omega=\lambda\|c_{\mathrm L}\|_2$ if $J$ is the heavy block and $\omega=0$ otherwise. For $z\ge1$ and $E\ge\max\{\rho/4,\omega\}$, the procedure below returns $h$, with $h_i=0$ for $i\notin J$, such that $w=\|\Lambda_J(h-c)_J\|_2$ satisfies
\[
 \Pr[w>E]\le z^{-2},\qquad
 \mathbb E[w^2\mathbf 1_{\{w>E\}}]\le3E^2z^{-2}.
\]
The expected regret of the call is at most $Cj(j+\log(2z))(E+\rho)/(\kappa E^2)$. All bounds hold conditionally on the information used to select $x$.
\end{lemma}

If $E\ge1/2$, return $h=0$. Otherwise use $\gamma_k$, $K$ and $\beta_k$ as in \cref{lem:rectcenter}, $T_k=\gamma_k+2\rho$ and $m_k=\lceil80000(j+2\log(2/\beta_k))/(\kappa\gamma_k)^2\rceil$. A coordinate $i\in J$ is active at stage $k$ if $\lambda_i>\gamma_k/4$. The first coordinate is always active. Probe it at $h_k\pm T_k\mathbf e_1$ and put $P_1=T_k$. Probe every other active coordinate at $h_k+T_k\mathbf e_1\pm t_i\mathbf e_i$ with $t_i=\min\{2,T_k/\lambda_i\}$, and put $P_i=\lambda_it_i$. From the means $Y_{i,\pm}$ of $m_k$ observations set $\widehat e_i=(Y_{i,+}^2-Y_{i,-}^2)/(4\kappa^2P_i)$ for active $i$ and $\widehat e_i=0$ otherwise. Let $g$ be the Euclidean projection of $\widehat e$ onto the centred ball of radius $\gamma_k$. For $i\in J$, set $h_{k+1,i}$ to $h_{k,i}-g_i/\lambda_i$ clipped to $[-1/2,1/2]$. Return $h_{K+1}$. All probes lie in the output box.

\begin{proof}
Write $e=h_k-c$ and suppose $\|\Lambda_Je_J\|_2\le\gamma_k$. Because $\lambda_1=1$ and $|e_1|\le\gamma_k$, every probe is at $N$-distance at least $T_k-\gamma_k=2\rho$ from $c$. Hence every mean equals $\kappa$ times that distance. The offset $T_k\mathbf e_1$ vanishes at $i\ne1$, and the coordinates outside $J$ add the same $\omega^2$ to both squared distances. Thus the squared distances $\Delta_{i,\pm}^2$ of the two probes satisfy $\Delta_{i,+}^2-\Delta_{i,-}^2=4\lambda_i^2t_ie_i$, as in \eqref{eq:keypower}. Each distance is at most $3\gamma_k+4\rho+\omega\le20\gamma_k$, because $\rho\le4E<4\gamma_k$ and $\omega\le E<\gamma_k$. Moreover, $P_i\ge\gamma_k/2$ for every active $i$. Let $\eta_{i,\pm}$ be the noise means divided by $\kappa$. Then
\[
 |\widehat e_i-\lambda_ie_i|\le20(|\eta_{i,+}|+|\eta_{i,-}|)+\frac{\eta_{i,+}^2+\eta_{i,-}^2}{2\gamma_k}.
\]
For a standard Gaussian vector $G$ in $\mathbb R^a$, $\mathbb E[\exp(\|G\|_2^2/4)]=2^{a/2}$, and Markov's inequality gives $\Pr[\|G\|_2^2\ge2a+4s]\le e^{-s}$ for $s\ge0$. With $s=\log(2/\beta_k)$ and the choice of $m_k$, $\|\eta_\pm\|_2\le\gamma_k/200$ for both signs with conditional probability at least $1-\beta_k$. On this event the error on the active coordinates is below $\gamma_k/4$. The projection keeps this bound because the ball contains $(\lambda_ie_i)_i$. Clipping keeps it because $|c_i|\le1/2$. The inactive coordinates of $J$ stay at zero and contribute at most $(\gamma_k/4)\|c\|_2\le\gamma_k/8$. Hence $\|\Lambda_J(h_{k+1}-c)_J\|_2<\gamma_{k+1}$. On every realization, $\|\Lambda_J(h_{k+1}-h_k)_J\|_2\le\gamma_k$, since clipping is $1$-Lipschitz and fixes $h_k$. The rest of the proof of \cref{lem:rectcenter} applies verbatim. A first failure at stage $k$ leaves an error of at most $3\gamma_k$, and summing $\beta_k$ and $9\gamma_k^2\beta_k$ gives the two bounds. Each probe at stage $k$ has expected regret at most $C\kappa(\gamma_k+\rho)$, because $\omega<\gamma_k$. Stage $k$ has at most $2jm_k$ probes, and the sum over stages is geometric in $1/\gamma_k$, as in \cref{lem:rectcenter}.
\end{proof}

\paragraph{Three policies.}
Consider the thresholds $j\in\{0,b,d\}$, which calibrate no coordinates, the heavy block, or all coordinates during the measurements. Put
\[
 F_0=\max\{\psi_1,\psi_2\},\quad F_b=\psi_2,\quad F_d=0,\qquad
 L_0=D,\quad L_b=\max\{D,\ell_1\},\quad L_d=\ell_2 .
\]

\begin{lemma}[Threshold policies]\label{lem:threepolicies}
For each $j\in\{0,b,d\}$ and $0<\varepsilon\le\kappa/8$, $V_n\le C\min\{n\varepsilon,\max\{F_j,L_j\}\}$.
\end{lemma}

\begin{proof}
Put $H=\max\{2F_j,L_j\}\ge D$, $\delta=D/H$, $z=n\varepsilon/H$ and $E=\rho/(2\sqrt2\delta)\ge\rho/4$. If $z\le1$, the origin suffices. Otherwise run the three phases of \cref{alg:finite} with width $\delta$ and $m=\lceil\sqrt n/(\varepsilon\delta)\rceil$ rounds per sign. The final centre comes from \cref{lem:weightcal} at $\widetilde u$, with $J$ equal to all coordinates and accuracy $\rho/2$. For $j=0$, measure along a Haar basis with $h_r=0$. For $j\in\{b,d\}$, measure along the coordinate basis with $h_r$ given by \cref{lem:weightcal} at $\mathbf e_r/2$ with accuracy $E$, using the heavy block for $j=b$ and all coordinates for $j=d$.

A measurement along $v$ with centre estimate $h$ is unmasked when $\delta N(h-Wv/2)\le\rho/2$. This holds if both $\delta\|(h-Wv/2)_{\mathrm H}\|_2$ and $\delta\lambda\|(h-Wv/2)_{\mathrm L}\|_2$ are at most $\rho/(2\sqrt2)$. From $\rho/\delta=zH^2/(n\kappa D)$, $\psi_1^2=n\kappa D\sqrt{b/d}$ and $\psi_2^2=n\kappa D\lambda$ we obtain the following. If $H\ge2\psi_2$, then $\lambda\le\rho/(4z\delta)$. If $H\ge2\psi_1$, then $\sqrt{b/d}\le\rho/(4z\delta)$.

For $j=0$, the light part is at most $\delta\lambda/2\le\rho/(8z)$. The heavy part fails only if $\|W_{\mathrm H}v\|_2>\rho/(\sqrt2\delta)$, where $W_{\mathrm H}$ is the heavy block of rows of $W$. This threshold is at least $2\sqrt2z\sqrt{b/d}$. Let $P$ project onto the row space of $W_{\mathrm H}$, which has dimension at most $b$. Then $\|W_{\mathrm H}v\|_2\le\|Pv\|_2$. The random-basis argument in the proof of \cref{thm:rectupper}, with $a=\sqrt{b/d}$, therefore bounds the masking bias by $C\|u\|_2^2z^{-4}$ and the masking probability by $105z^{-8}$. On the masked event the light part adds at most $\kappa\delta\lambda/2\le\varepsilon$ to the wall, so the excess wall cost is at most $C\varepsilon z^{-4}$ per measurement. For $j\in\{b,d\}$, the outputs outside $J$ contribute $\omega_r\le\lambda/2\le E$ at $\mathbf e_r/2$, so \cref{lem:weightcal} applies. A measurement is masked only when the calibration fails. As in the calibrated case of \cref{fp:finitep}, the bias is at most $\|u\|_2^2z^{-2}$ and the excess wall cost is at most $C\varepsilon z^{-2}$ per measurement.

The measurements cost $Cdm\varepsilon\le C(H+d\varepsilon)$. By \eqref{eq:rectbias}, the commitment costs at most $C(nd/(m\varepsilon\delta^2)+n\varepsilon z^{-2})\le C(H+H/z)$. The final calibration costs $Cd(d+\log(2z))/\varepsilon\le CH\log(2z)/z$, because $H\ge D$. For $j\in\{b,d\}$, the directional calls cost $Cdj(j+\log(2z))\delta/\varepsilon$. Since $H\ge L_j$ gives $H^3\ge d^2j^2n^{3/2}$, this is at most $CH\log(2z)/z$. The total is at most $CH$, and $z>1$ means $H<n\varepsilon$.
\end{proof}

\paragraph{Proof of \cref{prop:weighted}.}
If $\psi_2>G$, then $\ell_2\le G$ because $\min\{\psi_2,\ell_2\}\le G$, and the threshold $j=d$ has $\max\{F_d,L_d\}\le G$. If $\psi_2\le G<\psi_1$, then $\ell_1\le G$, and $j=b$ has $\max\{F_b,L_b\}\le G$. Otherwise $j=0$ has $\max\{F_0,L_0\}\le G$. \Cref{lem:threepolicies} gives $V_n\le C\min\{n\varepsilon,G\}$ at every admissible scale. Taking the supremum over $\varepsilon\le\kappa/8$ and combining with the lower bound proves the proposition. \hfill$\square$

\section{General diagonal weights}\label{app:diag}
This appendix extends \cref{prop:weighted} to every diagonal weight matrix. Let the wall be $\kappa\|\Lambda(y-Wx)\|_2$ with $\Lambda$ diagonal and $1=\lambda_1\ge\lambda_2\ge\cdots\ge\lambda_d>0$. Setting $\lambda_1=1$ loses no generality, because $\kappa\|\Lambda z\|_2=\kappa\lambda_1\|(\Lambda/\lambda_1)z\|_2$. Write $N(z)=\|\Lambda z\|_2$. Under $\kappa\le(3\|\lambda\|_2+1)^{-1}$ the loss is convex, lies in $[0,1]$ and is $1$-Lipschitz, as in \cref{app:weighted}. For $0<\theta\le1$ let $k(\theta)=|\{i:\lambda_i\ge\theta\}|$, and define
\begin{align*}
 \psi(\theta)&=\sqrt{\kappa\theta}\,(d\,k(\theta))^{1/4}n^{3/4},\qquad
 \ell(\theta)=(d\,k(\theta))^{2/3}\sqrt n,\\
 G_\Lambda&=\max\Big\{D,\ \sup_{0<\theta\le1}\min\{\psi(\theta),\ell(\theta)\}\Big\}.
\end{align*}
The supremum is attained at a weight, because $k$ is constant between consecutive weights and $\psi$ increases with $\theta$. Let $m$ be the number of distinct weights and $\Gamma_\Lambda=\min\{m,1+\log_2(1/\lambda_d)\}$.

\begin{theorem}[Diagonal weights]\label{th:diag}
Let $d\ge4$ and $n\ge1$, and let $\mathcal V_\Lambda$ be the minimax regret at the worst revealed $0<\varepsilon\le\kappa/8$. For a universal constant $C$,
\[
 \min\{n\kappa,G_\Lambda\}/C\le\mathcal V_\Lambda\le C\,\Gamma_\Lambda^{1/4}\min\{n\kappa,G_\Lambda\}.
\]
At every admissible signal scale, $V_n\le C\,\Gamma_\Lambda^{1/4}\min\{n\varepsilon,G_\Lambda\}$.
\end{theorem}

For each threshold $\theta$, the coordinates of weight at least $\theta$ form a Euclidean wall of dimension $k(\theta)$ and slope $\kappa\theta$ once the heavier coordinates are scaled down to $\theta$. The term $\min\{n\kappa,\psi(\theta),\ell(\theta)\}$ is the rate of \cref{th:rank} for this wall, with $n\kappa\theta$ replaced by $n\kappa$. Thus a weighted Euclidean wall is as hard as its hardest isotropic sub-wall, up to the factor $\Gamma_\Lambda^{1/4}$. For $\lambda\equiv1$ the theorem is the case $p=2$ of \cref{th:main}. For two weight levels $\Gamma_\Lambda\le2$, and the theorem recovers \cref{prop:weighted}.

\paragraph{Polynomial weights.}
Let $\lambda_i=i^{-\alpha}$ with $\alpha>1/2$, so that the admissible slope is bounded below by a constant depending on $\alpha$. Then $k(\theta)\asymp\theta^{-1/\alpha}$, $\psi$ increases and $\ell$ decreases in $\theta$. Up to constants depending on $\alpha$, the supremum in $G_\Lambda$ is therefore attained where $\psi=\ell$, that is, where $\kappa\theta\sqrt n=(dk)^{5/6}$ with $\theta=k^{-\alpha}$. This gives
\[
 k_\star=(\kappa^6n^3d^{-5})^{1/(6\alpha+5)},\qquad
 (dk_\star)^{2/3}\sqrt n=\kappa^{4/(6\alpha+5)}\,d^{\,2/3-10/(3(6\alpha+5))}\,n^{1/2+2/(6\alpha+5)} .
\]
Whenever $\sqrt d\le k_\star\le d$ and $n\kappa$ exceeds this value, \cref{th:diag} gives $\mathcal V_\Lambda$ of this order, up to constants depending on $\alpha$ and the factor $(1+\alpha\log_2d)^{1/4}$. The exponent of $n$ moves from $3/4$ to $1/2$ as $\alpha$ grows from $1/2$, and equals $15/22$ for $\alpha=1$. For $\ell_p$ walls, the exponent of $n$ in \cref{th:main} only takes the values $1$, $3/4$ and $1/2$.

\paragraph{Equalizing sections.}
The lower bound applies \cref{prop:section} to sections on which the wall is round. Such sections are not spanned by coordinate vectors in general. They pair heavy with light coordinates.

\begin{lemma}[Equalizing sections]\label{lem:equalize}
For every $0<\theta\le1$ there are a subspace $\mathcal Y$ and a weight $\theta_{\mathcal Y}\ge\theta$ such that $\dim\mathcal Y\ge k(\theta)/2$ and $N(z)=\theta_{\mathcal Y}\|z\|_2$ for every $z\in\mathcal Y$.
\end{lemma}

\begin{proof}
Let $b'=\lambda_l^2<\vartheta^2\le\lambda_i^2=a'$. The coefficients $\alpha^2=(\vartheta^2-b')/(a'-b')\in(0,1]$ and $\beta^2=1-\alpha^2$ give a unit vector $\alpha\mathbf e_i+\beta\mathbf e_l$ with $N$-norm $\vartheta$. Unit vectors with pairwise disjoint supports are orthonormal. If each has $N$-norm $\vartheta$, then $N(z)^2=\vartheta^2\|z\|_2^2$ on their span, because squares of disjoint combinations have no cross terms. If $k(\theta)\le d/2$, at least $k(\theta)$ coordinates have weight below $\theta$. Pair every coordinate of weight at least $\theta$ with a distinct lighter one, and take $\vartheta=\theta$. A coordinate of weight exactly $\theta$ gives $\alpha=1$. The span has dimension $k(\theta)$. Otherwise let $i_0=\lceil d/2\rceil$ and $\theta'=\lambda_{i_0}\ge\theta$. Take $\mathbf e_i$ for every coordinate of weight $\theta'$, and pair as many heavier coordinates as possible with distinct lighter ones at level $\vartheta=\theta'$. At most $i_0-1$ coordinates are heavier than $\theta'$, and at least $i_0$ have weight at least $\theta'$. Hence the span has dimension at least $d/2\ge k(\theta)/2$.
\end{proof}

\paragraph{Lower bound.}
Fix $\theta$ and take $\mathcal Y$ and $\theta_{\mathcal Y}$ from \cref{lem:equalize}, with $k_{\mathcal Y}=\dim\mathcal Y$. The unit ball of $N$ on $\mathcal Y$ is a Euclidean ball of radius $1/\theta_{\mathcal Y}$. As in \cref{app:weighted}, $g_{\mathcal Y}=\theta_{\mathcal Y}$, $a_{\mathcal Y}^2\ge(2e/\pi)\theta_{\mathcal Y}^2k_{\mathcal Y}/d$ and $H_{\mathcal Y}^3\ge(2e/\pi)d^2k_{\mathcal Y}^2$. Since $\theta_{\mathcal Y}\ge\theta$ and $k_{\mathcal Y}\ge k(\theta)/2$, the second term of \eqref{eq:section-envelope} is at least $\frac34\min\{n\kappa,\psi(\theta),\ell(\theta)\}$ whenever $k_{\mathcal Y}\ge4$. If $k_{\mathcal Y}\le3$, then $k(\theta)\le7$, so $\ell(\theta)\le(7d)^{2/3}\sqrt n\le3D$, and \cref{lem:sign} covers this $\theta$ up to a factor three. Taking the supremum over $\theta$ gives $\mathcal V_\Lambda\ge\min\{n\kappa,G_\Lambda\}/C$.

\paragraph{Calibration with an uncalibrated tail.}
For $0\le j\le d$, let $\Lambda_{\le j}$ and $\Lambda_{>j}$ restrict $\Lambda$ to the first $j$ and to the last $d-j$ coordinates. A threshold policy calibrates the first $j$ coordinates and keeps the others at output zero. Their residual can be large when the input direction is unfavourable, so the calibration must remain controlled in that case.

\begin{lemma}[Calibration with a tail]\label{lem:tailcal}
Let $1\le j\le d$, and run the procedure of \cref{lem:weightcal} with $J=\{1,\ldots,j\}$ at an input $\|x\|_2\le1/2$. Write $c=Wx$, $\omega=\|\Lambda_{>j}c_{>j}\|_2$ and $w=\|\Lambda_{\le j}(h-c)_{\le j}\|_2$, and let $E\ge\rho/4$ and $z\ge1$. If $\omega\le E$, the conclusions of \cref{lem:weightcal} hold. For every $\omega$, $w\le3/2$ and $\mathbb E[w]\le2E+3\omega$. The expected regret of the call is at most $Cj(j+\log(2z))(E+\rho+\omega)/(\kappa E^2)$.
\end{lemma}

\begin{proof}
The proof of \cref{lem:weightcal} uses $\omega$ only through $\omega\le E$, which gives the first claim. Let $\mathcal F_k$ be the event that the noise radius at stage $k$ exceeds $\gamma_k/200$, so that $\Pr[\mathcal F_k]\le\beta_k$. Call stage $k$ good if $\mathcal F_k$ fails and $\omega\le\gamma_k$. By the one-stage argument in the proof of \cref{lem:weightcal}, a good stage that starts with error at most $\gamma_k$ ends with error below $\gamma_{k+1}$. On every realization, a stage moves the estimate by at most $\gamma_k$. Hence the final error is at most $E$ if every stage is good, and at most $3\gamma_k$ if $k$ is the first stage that is not good. That stage either has $\mathcal F_k$ or has $\gamma_k<\omega$. Therefore
\[
 w\le\max\{E,3\omega\}+3\sum_k\gamma_k\mathbf 1_{\mathcal F_k},\qquad w\le\gamma_0+\sum_k\gamma_k\le3/2 .
\]
The bound $\sum_k\gamma_k\beta_k\le\frac27Ez^{-2}$ gives $\mathbb E[w]\le2E+3\omega$. The same argument at every stage gives $\mathbb E\|\Lambda_{\le j}(h_k-c)_{\le j}\|_2\le2\gamma_k+3\omega$. Each probe at stage $k$ then has expected regret at most $C\kappa(\gamma_k+\rho+\omega)$, and the sum over stages is geometric, as in \cref{lem:rectcenter}.
\end{proof}

\paragraph{Haar tails.}
Let $s_j=(d^{-1}\sum_{i>j}\lambda_i^2)^{1/2}$, and let $M$ be the matrix of the rows $i>j$ of $\Lambda W$.

\begin{lemma}[Tails of the uncalibrated residual]\label{lem:haartail}
Let $v$ be uniform on the unit sphere. Then $\mathbb E[\|Mv\|_2^8]\le105\,s_j^8$ and $\mathbb E\|Mv\|_2\le s_j$. Consequently, for every $\tau\ge zs_j$,
\begin{align*}
 \Pr[\|Mv\|_2>\tau]&\le105z^{-8},\qquad
 \mathbb E[\|Mv\|_2\mathbf 1_{\{\|Mv\|_2>\tau\}}]\le105\tau z^{-8},\\
 \mathbb E[\langle u,v\rangle^2\mathbf 1_{\{\|Mv\|_2>\tau\}}]&\le18\|u\|_2^2z^{-4}/d .
\end{align*}
\end{lemma}

\begin{proof}
Every row of $W$ has Euclidean norm at most one, so $\|M\|_F^2\le ds_j^2$. As in the proof of \eqref{fp:haar}, write $v=G/\|G\|_2$ with $G$ standard Gaussian, independent of $\|G\|_2$, and use $\mathbb E\|G\|_2^8\ge d^4$. In a singular basis of $M$, $\|MG\|_2^2=\sum_l\sigma_l^2g_l^2$, and Minkowski's inequality in $L^4$ with $\mathbb E g^8=105$ gives $\mathbb E\|MG\|_2^8\le105\|M\|_F^8$. Hence $\mathbb E\|Mv\|_2^8\le105\|M\|_F^8/d^4\le105s_j^8$. Also $\mathbb E\|Mv\|_2^2=\|M\|_F^2/d\le s_j^2$. Markov's inequality gives the first two bounds. The third follows from $\mathbb E\langle u,v\rangle^4=3\|u\|_2^4/(d(d+2))$ and the Cauchy--Schwarz inequality, with $\sqrt{315}\le18$.
\end{proof}

\paragraph{Threshold policies.}
For $0\le j\le d$ put $F_j=\sqrt{\kappa ds_j}\,n^{3/4}$ and $L_j=\max\{D,(dj)^{2/3}\sqrt n\}$.

\begin{proposition}[Threshold policies]\label{prop:threshold}
For every $0\le j\le d$ and $0<\varepsilon\le\kappa/8$, $V_n\le C\min\{n\varepsilon,\max\{F_j,L_j\}\}$.
\end{proposition}

\begin{proof}
Put $H=\max\{2F_j,L_j\}\ge D$, $\delta=D/H$, $z=n\varepsilon/H$ and $E=\rho/(2\sqrt2\delta)\ge\rho/4$. If $z\le1$, the origin suffices. Otherwise measure along a Haar basis $(v_r)$ as in \cref{alg:finite}, with $m=\lceil\sqrt n/(\varepsilon\delta)\rceil$ rounds per sign. Use $h_r=0$ if $j=0$, and otherwise $h_r$ from \cref{lem:tailcal} at $v_r/2$ with accuracy $E$. The final centre comes from \cref{lem:weightcal} at $\widetilde u$ with $J$ equal to all coordinates and accuracy $\rho/2$.

Write $c_r=Wv_r/2$, $\omega_r=\|Mv_r\|_2/2$, $w_r=\|\Lambda_{\le j}(h_r-c_r)_{\le j}\|_2$ and $u_r=\langle u,v_r\rangle$. Since $\rho/\delta=zH^2/(n\kappa D)$ and $F_j^2=n\kappa Ds_j$, the condition $H\ge2F_j$ gives $\rho/\delta\ge4zs_j$. Let $\tau=2E=\rho/(\sqrt2\delta)\ge zs_j$ and $\mathcal G_r=\{\|Mv_r\|_2\le\tau\}=\{\omega_r\le E\}$. If $w_r\le E$ and $\omega_r\le E$, the residual of both signed queries has $N$-norm $\delta(w_r^2+\omega_r^2)^{1/2}\le\rho/2$, so both are unmasked. Hence masking requires $\mathcal G_r^c$, or $w_r>E$ on $\mathcal G_r$. Conditionally on $v_r$ the calibration noise is fresh. \Cref{lem:tailcal,lem:haartail} therefore bound the masking bias by
\[
 \sum_r\mathbb E[u_r^2\mathbf 1_{\{v_r\text{ masked}\}}]\le18\|u\|_2^2z^{-4}+z^{-2}\sum_r\mathbb E[u_r^2]\le19\|u\|_2^2z^{-2}.
\]
A signed query has quadratic regret at most $\varepsilon/2$, and its excess wall is at most $\kappa\delta(w_r+\omega_r)$ when masked. On $\mathcal G_r$ the expectation of $(w_r+\omega_r)\mathbf 1_{\{w_r>E\}}$ is at most $7Ez^{-2}$. On $\mathcal G_r^c$, \cref{lem:tailcal} gives $\mathbb E[w_r\mid v_r]\le2E+3\omega_r$, and \cref{lem:haartail} bounds the expectation of $(2E+4\omega_r)\mathbf 1_{\mathcal G_r^c}$ by $630Ez^{-8}$. Since $\kappa\delta E\le\varepsilon$, the excess wall cost is at most $C\varepsilon z^{-2}$ per measurement.

The measurements cost $Cdm\varepsilon\le C(H+d\varepsilon)$. By \eqref{eq:rectbias}, the commitment costs at most $C(nd/(m\varepsilon\delta^2)+n\varepsilon z^{-2})\le C(H+H/z)$. The final calibration costs $Cd(d+\log(2z))/\varepsilon\le CH\log(2z)/z$, because $H\ge D$. By \cref{lem:tailcal}, with $\mathbb E\omega_r\le s_j/2\le E$ from \cref{lem:haartail} and $\rho\le2\sqrt2E$, the $d$ directional calls cost $Cdj(j+\log(2z))\delta/\varepsilon$. Since $H\ge L_j$ gives $H^3\ge d^2j^2n^{3/2}$, this is at most $CH\log(2z)/z$. The total is at most $CH$, and $z>1$ means $H<n\varepsilon$.
\end{proof}

\begin{lemma}[Comparison]\label{lem:compare}
$\min_{0\le j\le d}\max\{F_j,L_j\}\le(4\Gamma_\Lambda)^{1/4}G_\Lambda$.
\end{lemma}

\begin{proof}
Group the coordinates into $\Gamma$ consecutive groups of decreasing weight. The groups are either the $m$ weight levels or the nonempty dyadic bands $\{2^{-b-1}<\lambda_i\le2^{-b}\}$, and a band containing $\lambda_d$ or a larger weight has $b\le\log_2(1/\lambda_d)$. Let $\theta_g$ be the smallest weight of group $g$. Within a group the weights lie in $[\theta_g,2\theta_g]$. The threshold $j_g$ that calibrates groups $1,\ldots,g$ equals $k(\theta_g)$, so $L_{j_g}=\max\{D,\ell(\theta_g)\}$ and $L_0=D$. A later group satisfies $\sum_{i\in g'}\lambda_i^2\le4\theta_{g'}^2k(\theta_{g'})$. Summing over at most $\Gamma$ later groups gives
\[
 F_{j_g}^4=\kappa^2d^2n^3s_{j_g}^2\le4\Gamma\max_{g'>g}\kappa^2\theta_{g'}^2d\,k(\theta_{g'})\,n^3=4\Gamma\max_{g'>g}\psi(\theta_{g'})^4 .
\]
Let $g$ be the last group with $\psi(\theta_g)>G_\Lambda$, or $g=0$ if there is none. Every later group has $\psi\le G_\Lambda$. If $g\ge1$, then $\ell(\theta_g)\le G_\Lambda$ because $\min\{\psi(\theta_g),\ell(\theta_g)\}\le G_\Lambda$. Hence $\max\{F_{j_g},L_{j_g}\}\le(4\Gamma)^{1/4}G_\Lambda$.
\end{proof}

\paragraph{Proof of \cref{th:diag}.}
\Cref{prop:threshold,lem:compare} give $V_n\le C\Gamma_\Lambda^{1/4}\min\{n\varepsilon,G_\Lambda\}$ at every admissible scale. The supremum over $\varepsilon\le\kappa/8$ and the lower bound above prove the theorem. Whether the factor $\Gamma_\Lambda^{1/4}$ is necessary is open. It enters only through the intermediate term, where the policies pay the mean square of all uncalibrated weights and the section bound sees one round section. \hfill$\square$

\section{General convex losses}
\label{app:general}
Let $\mathcal C(s)$ contain all Borel measurable convex functions on $\mathcal A$ with values in $[0,1]$ and oscillation at most $s$, for $0<s\le1$. Define regret against the infimum, allowing a convex function to be discontinuous on the boundary. Write $V_n(\mathcal C(s))$ for unit Gaussian noise and a learner that knows $s$. The same lower bound below holds on the subset of $1$-Lipschitz losses with values in $[0,s]$.

\begin{proposition}[Dependence on range and noise]\label{th:general}
For $d\ge8$ and $n\ge1$,
\begin{align*}
 C^{-1}\min\{ns,\sqrt{sd}\,n^{3/4},d^{4/3}\sqrt n\}
 &\le V_n(\mathcal C(s))\\
 &\le 11\min\{ns,\sqrt{sd}\,n^{3/4}\}.
\end{align*}
The upper bound holds in every dimension. Consequently the first two terms give the minimax rate when $ns^2\le d^{10/3}$. For losses in $[0,B]$ and Gaussian noise of known standard deviation $\sigma\ge B$, the corresponding rate is $\min\{nB,\sqrt{B\sigma d}\,n^{3/4}\}$ whenever $n(B/\sigma)^2\le d^{10/3}$.
\end{proposition}

The upper bound uses gradient descent on a smoothed loss. Smoothing with width $\delta$ adds a cumulative bias of at most $ns\delta$, and estimating gradients from one noisy value per round costs order $d\sqrt n/\delta$. Balancing the two gives the width below.

\paragraph{Smoothing and gradient estimates.}
For $k\ge1$, let $\varrho_k(v)$ be the density proportional to $(1-\|v\|_2^2)_+^4$ on $\mathbb R^k$. Draw $V=(V_x,V_y)$ where $V_x$ has density $\varrho_d$ and $V_y=3(Z_1,\ldots,Z_d)$ with independent coordinates $Z_i$ of density $\varrho_1$, all independent of $V_x$. Denote the product density by $\varrho$ and its score by $\mathsf s(v)=\nabla\log\varrho(v)$ on its support interior. Put
\[
 \Gamma=\operatorname{diag}\big(I_d,(9d)^{-1}I_d\big),
 \qquad \mathcal I=\frac{40d^2+32d}{3},
\]
and write $\|v\|_\Gamma^2=v^\top\Gamma v$. In this norm the output cube has squared radius at most one.
For $n<16d^2/s^2$ play the origin. Otherwise put $\delta=\sqrt{d/s}\,n^{-1/4}$ and $\eta=\delta/((1-\delta)\sqrt{\mathcal I n})$. Start at $z_1=0$, draw independent copies $V_t$ of $V$ and play $A_t=(1-\delta)z_t+\delta V_t$, which is a convex combination of feasible points. Set
\[
 G_t=-\frac{1-\delta}{\delta}Y_t\,\mathsf s(V_t),\qquad
 z_{t+1}=\Pi^\Gamma_{\mathcal A}(z_t-\eta\Gamma^{-1}G_t),
\]
where $\Pi^\Gamma_{\mathcal A}$ is the projection onto $\mathcal A$ in the norm $\|\cdot\|_\Gamma$.

Write $f_\delta(z)=\mathbb E[f((1-\delta)z+\delta V)]$. Convexity gives $f_\delta(z)-f(z)\le\delta s$. A change of variables puts the shift inside the density in the convolution. Extend $f$ boundedly off the action set and differentiate the compactly supported density to obtain $\nabla f_\delta(z)=-(1-\delta)\mathbb E[f((1-\delta)z+\delta V)\mathsf s(V)]/\delta$ on the interior. The same expression extends to the boundary by continuity of the convolution and gives the supporting-plane inequality on $\mathcal A$. It follows that $G_t$ is conditionally unbiased for this gradient.

If $Z\sim\varrho_k$, then $\|Z\|_2^2\sim\operatorname{Beta}(k/2,5)$. Since its score equals $-8Z/(1-\|Z\|_2^2)$, the squared norm of the score has expectation
\[
 64\frac{\mathrm B(k/2+1,3)}{\mathrm B(k/2,5)}
 =\frac43k(k+8),
\]
where $\mathrm B$ is the beta function. Scaling a coordinate by three divides its squared score by nine. Thus $\mathbb E[\|\mathsf s(V)\|_{\Gamma^{-1}}^2]=\mathcal I$ and $\mathbb E[\|G_t\|_{\Gamma^{-1}}^2\mid z_t]\le2\mathcal I(1-\delta)^2/\delta^2$, since $\mathbb E[Y_t^2\mid A_t]\le2$. By nonexpansiveness of projection, expanding $\|z_t-\eta\Gamma^{-1}G_t-z\|_\Gamma^2$ and summing the resulting inequalities gives, for every comparator $z$,
\[
 \sum_{t=1}^n\mathbb E[f_\delta(z_t)-f_\delta(z)]
 \le\frac1\eta+\eta n\mathcal I\frac{(1-\delta)^2}{\delta^2}
 =\frac{2(1-\delta)\sqrt{\mathcal I n}}{\delta}.
\]
Taking an infimum, inserting $\mathcal I\le24d^2$ and the stated width proves the upper bound. For $n<16d^2/s^2$, $ns\le2\sqrt{sd}\,n^{3/4}$ and every fixed action costs at most $ns$.

\paragraph{A hard family contained in the input ball.}
We embed the model \eqref{eq:model} with a Euclidean wall in the coordinates of $x$, where all points have norm at most one and a slope of order $s$ is admissible. Put $d'=\lfloor d/2\rfloor$ and let $x',y'\in\mathbb R^{d'}$ be the first two blocks of $d'$ coordinates of $x$. The loss depends on $(x',y')$ only and equals the maximum in \eqref{eq:model} with input $x'$, output $y'$, $p=2$ and slope $\kappa=s/2$. The wall is at most $2\kappa=s$, the signal is at most $2\varepsilon\le s/8$, and their Lipschitz constants are at most $\sqrt{2}\kappa$ and $3\varepsilon/2$. The point $(u,Wu)$ has squared norm at most $1/2$ and is feasible for every parameter in the prior.

In dimension $d'$ with $\mathcal Y=\mathbb R^{d'}$, $a_{\mathcal Y}$ and $g_{\mathcal Y}$ in \eqref{eq:section-parameters} are of constant order, and $H_{\mathcal Y}\asymp d'^{4/3}$. As noted at the start of \cref{app:section-information}, \eqref{eq:linear-section} holds for this action set. At the scale \eqref{eq:section-critical} it proves the lower bound with $d'$ in place of $d$, and $d'\ge d/3$. Dividing observations by $\sigma$ scales the regret by $1/\sigma$ and gives the statement for losses in $[0,B]$ with $s=B/\sigma$.

\section{A controlled simulation of calibration cost}\label{app:experiment}
By \eqref{eq:cost-to-rate}, the wall norm affects the long-horizon rate through the calibration factor $\mathcal K$. This simulation tests the prediction $\mathcal K=d^{1+2/p}$ for probes that displace one coordinate. The probe locations, slope, tolerance and noise are fixed, and only the wall norm and the dimension vary.

\paragraph{Prediction.}
Averaging $m$ observations per probe leaves an approximately Gaussian error of order $1/(\kappa\sqrt m)$ in each coordinate estimate. The $\ell_p$ norm of $d$ such errors is of order $d^{1/p}/(\kappa\sqrt m)$ for finite $p$ and $\sqrt{\log d}/(\kappa\sqrt m)$ for the cube. Accuracy $E$ thus requires $2dm$ of order $d^{1+2/p}/(\kappa E)^2$ for finite $p$ and $d\log d/(\kappa E)^2$ for the cube.

\paragraph{Design.}
We simulate the coordinate estimates of one stage of \cref{lem:powertrack} at $\gamma=2E$ and $\rho=E$. The probe distances depend on the centre $c=Wx$ and its estimate $h$ only through $e=h-c$. For each wall and dimension we draw $4{,}000$ errors $e$ with Gaussian directions, each scaled to $\|e\|_p=2E$. The learner plays the $2d$ probes $h\pm t\mathbf e_i$ with $t=6E$, and each probe returns its distance plus an independent Gaussian error of standard deviation $1/(\kappa\sqrt m)$, the law of a normalized average of $m$ observations. For $p=2,4$ these averages are clipped to $[0,8E]$, the difference of their $p$th powers is clipped to its range over $|e_i|\le2E$, and $\widehat e_i$ inverts \eqref{eq:keypower}. For the cube, $\widehat e_i$ is half the difference of the two averages, clipped to $[-2E,2E]$.

A draw succeeds when $\|\widehat e-e\|_p\le E$. This criterion concerns the coordinate estimates alone, before the projection that ends a stage in \cref{lem:powertrack}. With the draws and the standardized noise held fixed, we treat $m$ as a positive real number and find by bisection the value at which $90\%$ of the draws succeed.

\begin{table}[htbp]
\centering
\begin{tabular}{@{}lcccccc@{}}
\toprule
Wall & $d=16$ & $d=64$ & $d=256$ & $d=1024$ & Fitted exponent & $1+2/p$\\
\midrule
Euclidean & $4.2\times10^{2}$ & $5.7\times10^{3}$ & $8.1\times10^{4}$ & $1.2\times10^{6}$ & $1.94$ & $2$\\
$\ell_4$ & $1.7\times10^{2}$ & $1.2\times10^{3}$ & $8.7\times10^{3}$ & $6.3\times10^{4}$ & $1.42$ & $1.5$\\
Cube & $1.1\times10^{2}$ & $6.2\times10^{2}$ & $3.2\times10^{3}$ & $1.5\times10^{4}$ & $1.16$ & $1$\\
\bottomrule
\end{tabular}
\caption{Queries $2dm$ at which the coordinate estimates of a centre error of norm $2E$ have error at most $E$ in $90\%$ of the draws, in units of $(\kappa E)^{-2}$. The fitted exponent is the least-squares slope of the log query count in $\log d$ over $d\ge64$. The predicted order for the cube is $d\log d$.}\label{tab:calibration}
\end{table}

\paragraph{Findings.}
\cref{tab:calibration} shows that the fitted exponent increases with $1/p$, as predicted. For finite $p$ it lies slightly below $1+2/p$. The $90\%$ quantile of the $\ell_p$ norm of a Gaussian vector exceeds its typical value by a relative amount of order $d^{-1/2}$, which lowers the slope at finite $d$. For the cube the slope exceeds one because of the factor $\log d$. The block tests in \cref{app:group} remove this factor and attain $\mathcal K=d$. On $4{,}000$ fresh draws per cell, the success rate at the selected $m$ lies between $0.889$ and $0.912$.

\end{document}